\ifx\XeTeXrevision\undefined\pdfoutput=1\fi
\documentclass[pdflatex,iicol,sn-mathphys-ay]{sn-jnl}

\usepackage{graphicx}
\usepackage{multirow}
\usepackage{amsmath,amssymb,amsfonts}
\usepackage{booktabs}
\usepackage{microtype}
\usepackage{nicefrac}
\usepackage{xspace}
\usepackage{placeins}
\usepackage{capt-of}
\usepackage{cleveref}

\hypersetup{bookmarksdepth=3}
\graphicspath{{./}}

\newcommand{\Lfm}{\mathcal{L}_{\mathrm{FM}}}

\newcommand{\Lphoto}{\mathcal{L}_{\mathrm{photo}}}
\newcommand{\Lfmzero}{\ensuremath{\overline{\mathcal{L}}_{\mathrm{FM}}^{(0)}}\xspace}
\newcommand{\flowresultsbarrier}{}

\begin{document}

\title[When Frozen Foundation Features Help Geometry]{When Frozen Foundation Features Help Geometry: Learning Correspondence with No Extra Inference Cost}

\author*[1]{\fnm{Sebasti\'an} \sur{Salazar-Colores}}
\email{sebastian.salazar@cio.mx}
\author[2]{\fnm{Pedro Alfonso} \sur{Ram\'irez-Pedraza}}
\author[3]{\fnm{E. Ulises} \sur{Moya-S\'anchez}}
\author[2]{\fnm{Juan} \sur{Terven}}
\author[4]{\fnm{Thomas} \sur{Batard}}

\affil*[1]{\orgname{Centro de Investigaciones en \'Optica, A.C. (CIO)},
  \orgaddress{\city{Le\'on}, \state{Guanajuato}, \country{Mexico}}}
\affil[2]{\orgname{CICATA, Instituto Polit\'ecnico Nacional},
  \orgaddress{\city{Quer\'etaro}, \country{Mexico}}}
\affil[3]{\orgdiv{Direcci\'on de Inteligencia Artificial},
  \orgname{Gobierno de Jalisco},
  \orgaddress{\city{Guadalajara}, \state{Jalisco}, \country{Mexico}}}
\affil[4]{\orgname{Centro de Investigaci\'on en Matem\'aticas (CIMAT)},
  \orgaddress{\city{Guanajuato}, \country{Mexico}}}

\abstract{Vision systems need reliable geometry to navigate and measure within limited
computational resources. Learning correspondence from image appearance is difficult
when lighting changes or texture is weak. Frozen visual features offer another
training signal. We examine when this signal improves stereo, optical flow, and
monocular depth alongside existing supervision using Feature-Metric Correspondence
(FM-Corr), an auxiliary loss that compares cached
features at locations selected by predicted geometry. Deployment keeps the same
architecture, inputs, operations, and inference cost. In drive-disjoint stereo
adaptation with matched data exposure, the DINOv2
and VGG-16 extractors lower mean disparity error on the ETH3D dataset by 2.84\%
and 8.67\%; both paired confidence intervals include zero. Cached source disparities
provide a stronger teacher, reducing error by 51.19\% in the separate 5,000-update
comparison. In optical flow, DINOv2 lowers zero-shot error on the KITTI dataset by
2.57\% across five seeds. A 30-model depth study finds essentially unchanged
clean KITTI error and no gain from local weighting. A separate eight-seed study
under an exposure-perturbed photometric objective reduces depth error by 9.98\%
against the baseline and 8.34\% against a random transformer with matched
architecture, sampling, and initial loss contribution. Both comparisons improve
in every seed. Transfer gains on the Make3D dataset are smaller. Frozen representations
can supervise correspondence without increasing inference cost; their benefit depends
on the training signal already available.}
\keywords{Self-supervised learning, Stereo matching, Monocular depth, Optical flow, Foundation models, Correspondence loss}
\maketitle

\section{Introduction}\label{sec:intro}

Vision systems that navigate a vehicle, guide a robot, or inspect a structure need
to estimate where surfaces lie and how they move. Errors in these estimates can
place an obstacle at the wrong distance or distort a measurement. These applications
also operate within memory and computation limits, so improving geometry cannot
always rely on a larger predictor. Stereo matching estimates disparity between two
views, optical flow estimates image motion, and monocular depth estimates scene
structure from a single camera at prediction time. In self-supervised depth,
neighboring frames provide the correspondence used during training. Relating image
locations that describe the same scene point therefore connects the three tasks.

Learning geometry without labels often begins with a simple observation. If a
prediction identifies the same scene point in two images, their RGB values should
agree~\citep{godard2019monodepth2,meister2018unflow}. A photometric loss measures this
agreement and supplies a dense training signal. However, exposure and illumination
can make the same point look different, while weak texture can make different
locations look alike. Occlusion can remove the correspondence altogether. These
conditions allow a network to reduce its image-reconstruction loss without
necessarily improving the geometry that matters outside the training domain.

Large visual models pretrained on broad image collections offer a second way to
compare scene content. These vision foundation models provide reusable features
that describe more than raw color~\citep{oquab2024dinov2}. Using their features to
supervise training allows the geometric estimator to run alone afterward.
Feature-space reconstruction already supervises depth, pose, and optical flow
\citep{zhan2018deepfeature,shu2020featuremetric,spencer2020defeatnet,im2020unsupflow},
including frozen external descriptors used only during training~\citep{zhan2018deepfeature}.

The question is when this additional comparison helps the learner. A feature signal
may complement an unreliable photometric objective, add little beside existing
supervision, or be less useful than the geometry predicted by a strong source model.
We therefore ask under which training conditions frozen visual features improve
geometric learning, and how their contribution compares with these other sources
of supervision.

We study this question with Feature-Metric Correspondence (FM-Corr), an auxiliary
loss based on frozen, precomputed feature maps. The geometric network predicts where a pixel
should appear in another view. FM-Corr samples that location in the other view's
feature map and compares the two descriptors with cosine distance. The disagreement
updates the geometric network through the sampling coordinate. The external
extractor and its cached maps receive no gradients and are absent at inference.
The deployed model therefore retains its baseline inputs, architecture, operations,
and inference cost.

The experiments examine three training conditions. Stereo adaptation tests whether
feature supervision helps retain geometry learned by a strong source model, whose
cached disparities also provide a direct teacher for comparison. Supervised flow
finetuning tests whether the feature loss adds a useful cue beside motion labels.
Depth learning with clean and weakened photometric comparisons tests whether its
benefit changes when image appearance becomes a less reliable training signal.
Random-feature controls help assess how much the pretrained representation
contributes to these effects.

These conditions produce different answers. In drive-disjoint stereo with matched
repeat exposure, DINOv2 and VGG-16 reduce mean ETH3D error by 2.84\% and 8.67\%,
respectively, with inconclusive paired contrasts. Cached source disparities are a
stronger teacher, reducing error by 51.19\% in the clean 5,000-update comparison.
DINOv2 reduces zero-shot flow error by 2.57\%. In depth, it leaves clean KITTI
error essentially unchanged. A separate eight-seed comparison under a weakened
photometric objective lowers error by 9.98\% against baseline and 8.34\% against
a random transformer with the same architecture and feature sampling. Both
contrasts improve in every seed after matching the initial feature-loss contribution.
Local weighting does not improve the fixed feature target.

The contributions are threefold:
\begin{enumerate}
\item Paired studies of stereo adaptation, supervised flow transfer, and depth
learning that measure how the benefit changes with the training objective. The
exposure intervention changes the photometric objective and its identity mask
while keeping network inputs and cached features clean.
\item A common implementation of training-only feature supervision for disparity,
optical flow, and depth-and-pose warps, with no change to the deployed estimator.
\item Controls that compare pretrained fields with random features and source
outputs, and test resolution, loss weight, and local distinctiveness. An eight-seed
depth comparison holds the feature architecture, sampling, and initial loss
contribution fixed to assess the benefit of pretrained weights.
\end{enumerate}

\section{Related Work}\label{sec:related}

An external representation can help geometry through the training objective,
remain inside the predictor, or supply correspondences directly. A task model can
also teach through its predicted outputs. These choices determine what information
the geometric learner receives and whether an additional model is needed at
deployment.

\paragraph{Self-supervised geometry and adaptation.}
Photometric objectives learn geometry by reconstructing one view from another.
Monodepth2 combines temporal reprojection with minimum reprojection and
auto-masking~\citep{godard2019monodepth2}; Lite-Mono reduces the estimator's
cost~\citep{zhang2023litemono}, and Mono-ViFI extends its temporal
context~\citep{liu2024monovifi}. Related image comparisons train stereo and
unsupervised flow~\citep{godard2017monodepth,meister2018unflow,stone2021smurf}.
Their usefulness depends on how well appearance identifies correspondence.
Unsupervised stereo adaptation uses these signals to update a source model from
unlabeled target pairs. Existing approaches study modular updates, learned
initializations, distillation, and federated adaptation
\citep{tonioni2019realtime,tonioni2019learning,wang2020fasterstereo,poggi2024federatedstereo}.
Our stereo experiments examine retention: how much geometry an auxiliary target
preserves when photometric adaptation degrades a strong source checkpoint.

\paragraph{Feature-space warp supervision.}
A feature-metric loss compares representations at locations linked by predicted
geometry. Zhan et al. use auxiliary deep-feature reconstruction for depth and visual
odometry, including a frozen external descriptor used only during
training~\citep{zhan2018deepfeature}. Feature-Metric Loss trains a dedicated FeatureNet for depth and
egomotion~\citep{shu2020featuremetric}; DeFeat-Net learns features jointly with depth
and pose~\citep{spencer2020defeatnet}; and learned features also supervise flow and
stereo warps~\citep{im2020unsupflow,chen2022daus,song2023sass}. Pixel-Perfect SfM
optimizes geometry against precomputed features, including
VGG-16~\citep{lindenberger2021pixelperfect}. Its optimized variables are cameras and
scene structure. FM-Corr studies fixed external fields across three geometric
estimators, with paired controls for the training signal, random features, and
source-output teachers.

\paragraph{Training-only teachers.}
Output distillation transfers predictions from a teacher to a
student~\citep{hinton2015distilling}, while generalized distillation treats
information available only during training~\citep{lopezpaz2016distillation}.
Learning without Forgetting preserves a previous model's outputs during further
learning~\citep{li2016learningwithoutforgetting}. Source-output teachers also appear
in stereo adaptation~\citep{wang2020fasterstereo}, and Fast-FoundationStereo
distills expensive stereo priors into a smaller
student~\citep{wen2026fastfoundationstereo}. FM-Corr supplies a feature comparison
instead of a task prediction. Our source-output control tests this distinction by
preserving disparities cached from a strong source model.

\paragraph{Representations used at prediction time.}
FlowSeek supplies foundation features to an optical-flow
network~\citep{poggi2025flowseek}; RoMa uses DINOv2 in a dense
matcher~\citep{edstedt2024roma}; CroCo v2 and DUSt3R use cross-view pretraining
\citep{weinzaepfel2023croco,wang2024dust3r}; and Depth Anything provides a pretrained
depth estimator~\citep{yang2024depthanything}. CoProU combines uncertainty across
views to weight photometric residuals; its two-frame depth predictor uses a frozen
foundation encoder with a DPT decoder~\citep{xie2026coprou}.
FoundationStereo and other feature
fusion methods also retain pretrained representations at deployment
\citep{wen2025foundationstereo,zhang2024pretrainedstereo,hybriddepth2025,
vankadari2024dusk,wang2025rose,wang2026smformer}. Their design gives each new image
access to that representation. A training-only target instead teaches an estimator
that subsequently runs alone.

\paragraph{Frozen features as correspondence fields.}
Multiview probes, cross-view completion, and learned feature alignment examine
whether visual representations identify corresponding points
\citep{elbanani2024probe3d,an2025crossview,liu2025mindgap}. DIFT, SD-DINO, and
DINO-Tracker use foundation features for matching and tracking
\citep{tang2023dift,zhang2023sddino,tumanyan2024dinotracker}. Perceptual losses also use
pretrained features to compare images~\citep{johnson2016perceptual,zhang2018lpips}.
In FM-Corr, predicted geometry selects the feature coordinates, and the task network
learns through those sampling locations. We therefore study both
the frozen field and the training condition in which it is used.

\section{Method}\label{sec:method}

\subsection{Frozen features as a training-only correspondence target}\label{sec:warps}

FM-Corr separates two operations. Predicted geometry determines where to look in a
second view; a frozen feature field measures whether the two locations agree.
The field should describe the same scene point similarly across views while
distinguishing nearby incorrect matches.

Consider a reference image $I_a$ and a second image $I_b$. At pixel
$\mathbf p=(u,v)^\top$, a network with parameters $\theta$ predicts a correspondence
$W_{a\to b}(\mathbf p;\theta)$. Photometric supervision compares the RGB values at
those locations:
\begin{equation}
\begin{split}
\Lphoto ={}&
\frac{1}{|\Omega_{\mathrm{photo}}|}\sum_{\mathbf p\in\Omega_{\mathrm{photo}}}\\[-1mm]
&\rho\!\left(I_a(\mathbf p),I_b[W_{a\to b}(\mathbf p;\theta)]\right).
\end{split}
\label{eq:photo}
\end{equation}
Here, brackets denote bilinear sampling, $\rho$ is the baseline image-comparison
penalty, and $\Omega_{\mathrm{photo}}$ contains the pixels retained by that
baseline. A lower value indicates closer RGB agreement. Stereo rejects samples
outside the right image; depth retains its native minimum reprojection and identity
auto-mask. These task-specific rules determine which image comparisons contribute
to learning.

The proposed feature loss asks the same correspondence to explain a second signal.
A frozen extractor $\Phi$ provides maps
$\Phi_\ell(I)\in\mathbb R^{H_\ell\times W_\ell\times C_\ell}$ at layers
$\ell\in\mathcal S$. A vector $\mathbf z_{a,\ell}(\mathbf p_\ell)$ describes the
reference location on layer $\ell$'s grid. The corresponding source vector is read
at $W^{(\ell)}_{a\to b}(\mathbf p_\ell;\theta)$, the task warp expressed on that grid.
Spatial augmentations are also applied to the cached maps to align their coordinates
with the images. This construction does not require group equivariance of $\Phi$.

We compare descriptor directions with cosine distance,
$\operatorname{cosim}(\mathbf x,\mathbf y)=
\mathbf x^\top\mathbf y/(\|\mathbf x\|_2\|\mathbf y\|_2)$, so feature norms do not
set the comparison scale. The cosine is evaluated on the sampled vectors, including
their norms after interpolation. On unit-normalized descriptors, cosine distance equals
half the squared Euclidean distance:
$1-\operatorname{cosim}(\mathbf x,\mathbf y)
=\tfrac12\|\widehat{\mathbf x}-\widehat{\mathbf y}\|_2^2$.
Averaging this disagreement over valid locations gives
\begin{equation}
\begin{split}
\Lfm
&=\sum_{\ell\in\mathcal S}\frac{w_\ell}{|\Omega_\ell^{\mathrm{FM}}|}
  \sum_{\mathbf p_\ell\in\Omega_\ell^{\mathrm{FM}}}\Bigl[1-\\
&\quad \operatorname{cosim}\!\Bigl(
  \mathbf z_{a,\ell}(\mathbf p_\ell),\\
&\qquad \mathbf z_{b,\ell}
  (W^{(\ell)}_{a\to b}(\mathbf p_\ell;\theta))\Bigr)\Bigr].
\end{split}
\label{eq:fmloss}
\end{equation}
Here, $w_\ell$ weights the selected layers and $\Omega_\ell^{\mathrm{FM}}$ is the
valid feature domain. Stereo and flow use task-specific feature-coordinate masks.
Depth additionally requires an in-image reprojection, positive depth, and
acceptance by the finest-scale identity mask. Consequently, the depth exposure
intervention also changes which feature locations contribute to the loss.
Flow's feature term does not use the
supervised-flow valid-pixel mask.

Stereo applies the term to its final disparity and averages three layers. Depth
uses its finest prediction scale, weights each of three layers by .33, and sums
the two adjacent source-frame losses. Flow uses one late layer. A low feature loss
means that the proposed locations have similar descriptors; it indicates useful
geometry only when the field distinguishes correct from incorrect matches.

The full objective adds this comparison to the native task loss:
\begin{equation}
\mathcal L = \mathcal L_{\mathrm{task}}+\lambda\Lfm .
\label{eq:total}
\end{equation}
For stereo and depth, $\mathcal L_{\mathrm{task}}$ contains photometric
reconstruction and edge-aware smoothness. Flow retains RAFT's supervised sequence
loss. Each FM-Corr arm keeps its baseline objective and weights; $\lambda$ weights
the additional feature term. Smoothness penalizes the $\ell_1$ spatial gradient of
normalized disparity, with image edges reducing the penalty. Its exact expression
and the baseline aggregation are given in Supplementary Section~S14.

\begin{figure*}[!tp]
\centering
\includegraphics[width=0.98\linewidth]{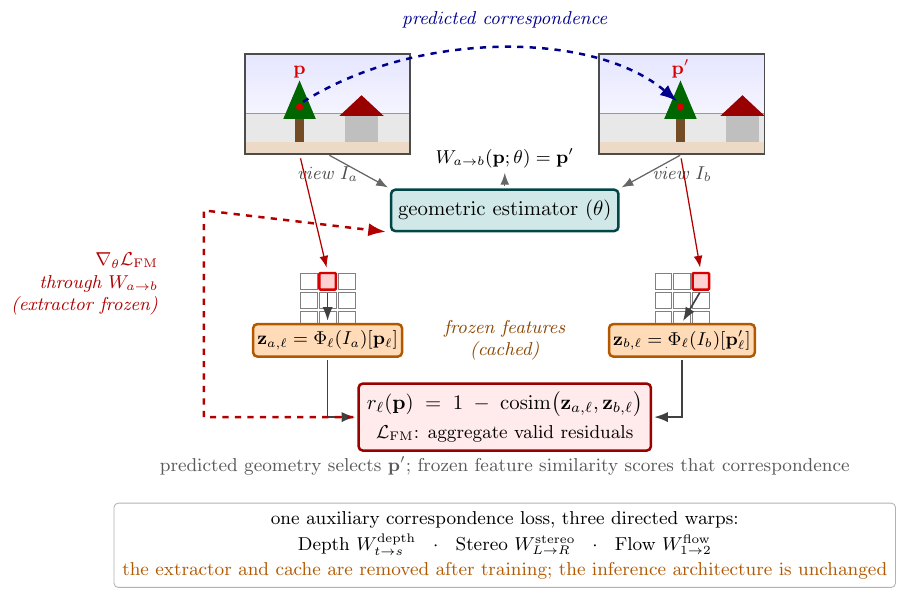}
\caption{FM-Corr during training. The task network predicts a directed geometric
warp, instantiated for depth, stereo, or flow in
\cref{eq:warp-stereo,eq:warp-flow,eq:warp-depth}. Cached external features score
the two locations joined by that warp. The displayed residual $r_\ell(\mathbf p)$ is
aggregated over valid locations and layers as in \cref{eq:fmloss}. The gradient reaches $\theta$ through the sampler; the
extractor is frozen and absent at inference}
\label{fig:method}
\end{figure*}

The source descriptor in \cref{eq:fmloss} depends on the predicted coordinate.
Its gradient therefore passes through the sampler and warp into the task network.
The cached descriptors receive no gradients. After training, the estimator runs
with its original inputs and operations, as illustrated in \cref{fig:method}.

\subsection{Three geometric warps}\label{sec:geometry}

Each task supplies a different answer to where the second view should be sampled.
Rectified stereo moves horizontally by the predicted disparity, flow moves in two
image directions, and depth projects a three-dimensional point into a neighboring
camera:
\begin{align}
W^{\mathrm{stereo}}_{L\to R}(\mathbf p;d)
&=\bigl(u-d(\mathbf p),\,v\bigr)^\top,
\label{eq:warp-stereo}\\
W^{\mathrm{flow}}_{1\to 2}(\mathbf p;\mathbf f)
&=\mathbf p+\mathbf f(\mathbf p),
\label{eq:warp-flow}\\
\mathbf X_t(\mathbf p)
&=D_t(\mathbf p)K^{-1}\widetilde{\mathbf p},\nonumber\\
W^{\mathrm{depth}}_{t\to s}(\mathbf p)
&=\pi\!\left(K\left[R_{t\to s}\mathbf X_t(\mathbf p)
+\mathbf t_{t\to s}\right]\right).
\label{eq:warp-depth}
\end{align}
Here, $d(\mathbf p)=u_L-u_R$ is positive disparity, and
$\mathbf f(\mathbf p)\in\mathbb R^2$ is motion from image 1 to image 2.
For depth, $D_t$ and the intrinsic matrix $K$ back-project
$\widetilde{\mathbf p}=(u,v,1)^\top$ into the point $\mathbf X_t$.
The predicted relative pose $(R_{t\to s},\mathbf t_{t\to s})$ transforms that point
to source camera $s$, and $\pi([x,y,z]^\top)=(x/z,y/z)^\top$ projects it into the
image~\citep{zhou2017sfmlearner,godard2019monodepth2}.

The feature grid is coarser than the image, so a feature index must be tied to its
actual image location. In the calibrated depth study, we read depth at the
descriptor center, apply the camera warp, and convert the projected image location
$\mathbf p'$ to feature index $(\mathbf p'-\mathbf o_\ell)/s_\ell$, using the source
stride $s_\ell$ and center offset $\mathbf o_\ell$. DINOv2 has stride 14 and first center
$(6.5,6.5)$, as does the random transformer used in the depth confirmation.
The random-CNN control has stride 16 and first center $(0,0)$.
Horizontal augmentation updates these centers along with the map.

Both calibrated depth studies use aligned RGB reconstruction. One clean control
uses endpoint-aligned feature coordinates to isolate their effect. The additional depth
studies and the stereo and flow experiments use their stated sampling
conventions. Supplementary Section~S14 gives the coordinate conversions, masks, and
sampler settings for each case.

\subsection{Feature targets and loss weight}\label{sec:features}

FM-Corr requires a spatial feature field, so its target need not be a foundation
model. We compare DINOv2, DINOv3, MAE, SigLIP, EVA-02, and ImageNet-supervised VGG-16
\citep{oquab2024dinov2,dinov3_2025,he2022mae,zhai2023siglip,fang2023eva02,simonyan2015vgg}.
For stereo and depth, the 24-block transformers supply blocks $\{8,16,23\}$
using zero-based indices. VGG supplies pre-ReLU conv3\_3, conv4\_3, and conv5\_3 features, pooled to
$12\times40$. Patch-16 and patch-14 targets use $12\times40$ and $14\times46$ grids,
respectively. Frozen random-CNN and learned FeatureNet controls test whether
simpler spatial fields can provide supervision; their architectures are described in
Appendix~\ref{app:details}.

The depth confirmation compares DINOv2 ViT-L/14 with the same transformer initialized
at random and frozen. Both provide three distinct 1024-channel maps, with the same
blocks, register tokens, preprocessing, and descriptor centers. Images are padded
from $192\times640$ to $196\times644$ to obtain the $14\times46$ grid. One random
extractor initialization is held fixed across student seeds.

Flow uses one late map. Its primary DINOv2 target consists of final-block attention
keys; the other transformers provide final-block outputs and VGG provides
conv5\_3. These different readouts support a target-sensitivity study rather than a
controlled ranking. The flow arm labeled SigLIP uses SigLIP~2 with non-native input
normalization and is excluded from family inference. Exact checkpoint identifiers,
preprocessing, and readouts are provided in Supplementary Section~S14.

Different fields can produce different initial loss scales. For stereo and clean
depth, the reference coefficient is set from initialization batches:
\begin{equation}
\lambda^*=\frac{r}{1-r}
\frac{\overline{\mathcal L_{\mathrm{task}}^{(0)}}}
{\overline{\Lfm^{(0)}}}.
\label{eq:lambda-reference}
\end{equation}
The bars denote batch means before endpoint evaluation, and $r$ is the intended
initial fraction of the total objective: approximately 13\% in stereo and 3\% in
clean depth. This balances scalar loss contributions. It does not equalize
gradients with respect to geometry or trainable parameters.

Stereo uses reference weights .10, .20, .15, .05, .04, and .09 for DINOv2, DINOv3,
MAE, SigLIP, EVA-02, and VGG-16. A shared relative grid
$\{\lambda^*/3,\lambda^*,3\lambda^*\}$ tests sensitivity. Flow uses $\lambda=1.0$;
the three-seed depth study uses $\lambda=.005$ for DINOv2 and the random CNN.
In the depth confirmation, DINOv2 retains .005 and the random transformer uses
.00614318, calibrated on the same initialization batches to match the weighted
feature loss before training. Supplementary Section~S18 gives the calibration.
A separate stereo control resamples DINOv2 to $12\times40$ and recalibrates its
coefficient from the initial losses. Its protocol is given in Supplementary
Section~S14.

\subsection{Experimental design}\label{sec:datasets}

The tasks examine three uses of the auxiliary: retaining transferred stereo
geometry, adding a flow cue beside motion labels, and supporting a weakened depth
objective. \Cref{tab:datasets} lists the training data and evaluation endpoints.
Full optimizer, augmentation, and supporting-control protocols are provided in
Supplementary Section~S15 (Online Resource~1).

\begin{table*}[!tp]
\centering
\caption{Training data and evaluation endpoints used for the three task-specific
questions. The stereo rows distinguish the all-raw and drive-disjoint adaptation corpora.}
\label{tab:datasets}
\small
\begin{tabular}{@{}p{2.9cm}p{3.1cm}p{5.9cm}@{}}
\toprule
Dataset & Role & Protocol \\
\midrule
KITTI raw~\citep{geiger2012kitti} & stereo adaptation & All-raw corpus: 5,315 unlabeled stride-8 pairs; drive-disjoint corpus: 3,775 pairs; $192\times640$ \\
ETH3D~\citep{schops2017eth3d} & stereo primary endpoint & 27 indoor/outdoor scenes with valid ground truth, zero-shot EPE \\
DrivingStereo~\citep{yang2019drivingstereo} & stereo replication & 500 fog and 500 rain frames with ground truth \\
KITTI 2015~\citep{menze2015object} & stereo/flow endpoint & 200 ground-truth pairs; all-raw stereo measurement is descriptive; drive-disjoint stereo evaluation; zero-shot flow evaluation \\
Sintel~\citep{butler2012sintel} & flow finetuning & supervised clean/final training split \\
KITTI \texttt{eigen\_zhou}~\citep{geiger2012kitti,eigen2014depth,garg2016unsupervised,zhou2017sfmlearner} & depth training/evaluation & standard monocular split; Eigen/Garg evaluation \\
Make3D~\citep{saxena2009make3d} & depth transfer endpoint & 134 images; center crop, median scaling, 70 m cap \\
\bottomrule
\end{tabular}
\end{table*}

\paragraph{Stereo adaptation.}
IGEV-Stereo starts from its public SceneFlow checkpoint
\citep{xu2023igev,mayer2016sceneflow}. We optimize its recurrent update path, including
the context projections and upsampling modules, on unlabeled KITTI raw pairs.
BatchNorm2d is held in evaluation mode; BatchNorm3d running statistics continue to
update. The baseline combines structural similarity (SSIM) and $\ell_1$
reconstruction with weight .85 on SSIM, an in-bounds mask, and $10^{-3}$ edge-aware
smoothness.

The all-raw corpus contains 5,315 pairs, including 15 frames corresponding to
KITTI-2015 training examples. Their labels were unused; KITTI evaluation in this regime
is therefore descriptive. ETH3D and DrivingStereo have no images in this corpus.
The drive-disjoint protocol removes all 29 mapped KITTI-2015 drives, leaving
3,775 pairs. We evaluate both 5,000 updates and 3,551 updates, the latter matching
the all-raw protocol's 3.7629 passes through the data with 3.7626 passes through the clean
corpus. Each primary comparison uses paired seeds 40--44 and its fixed final
checkpoint. ETH3D is the primary endpoint.

Training uses batch 4 and AdamW with learning rate $5\times10^{-5}$ after a
200-update warm-up. The source-output teacher caches the initial model's final
disparities. Its normalized discrepancy is
\begin{equation}
\mathcal{L}_{\mathrm{dist}}=
\frac{\operatorname{mean}_{n,\mathbf p}|d_\theta-\operatorname{stopgrad}(d_{\mathrm{src}})|}
{\operatorname{mean}_{n,\mathbf p}|d_{\mathrm{src}}|+10^{-7}}.
\label{eq:output-distill}
\end{equation}
Here, $n$ indexes batch elements, $\mathbf p$ indexes pixels, and
$\operatorname{stopgrad}$ keeps the cached source prediction fixed.
This replaces the feature term with a direct task target. The coefficient .1 was
selected using parameter displacement on a separate pilot seed, before the
five-seed endpoint comparison.

\paragraph{Optical flow.}
RAFT starts from FlyingChairs+FlyingThings pretraining and is finetuned on labeled
Sintel, then evaluated zero-shot on KITTI
\citep{teed2020raft,dosovitskiy2015flownet,mayer2016sceneflow,butler2012sintel}.
The five paired runs use the nominal 100,000-step schedule, batch 6,
$368\times768$ crops, and AdamW with learning rate $1.25\times10^{-4}$.
FM-Corr acts on the final flow prediction. Cached maps receive the recorded spatial
scale, flips, and crop under the feature-grid convention in Supplementary Section~S14.

\paragraph{Calibrated monocular depth.}
To test when the auxiliary helps, we compare ordinary photometric training with a
controlled exposure change. Only the source-image copies used by photometric
warping and identity reprojection are altered:
\begin{equation}
C_E(I_j)=\operatorname{clip}\!\left(2^{\sigma(j)E}I_j,0,1\right).
\label{eq:exposure}
\end{equation}
Here, $E$ is exposure in EV and $\sigma(j)\in\{-1,+1\}$ assigns each adjacent source
frame a fixed brightening or darkening, shared across arms and epochs.
The target image, depth and pose inputs, feature cache, and evaluation images stay
clean. This changes the training comparison while preserving the information
available to both networks.

The three-seed calibrated study trains Monodepth2 with an ImageNet-initialized ResNet18 on
39,810 KITTI triplets at $192\times640$, using batch 12 and paired seeds 46--48.
Adam runs for 20 epochs: 14 at $10^{-4}$ and six at $10^{-5}$. Smoothness has weight
$10^{-3}/2^k$ at prediction scale $k\in\{0,1,2,3\}$, retained across all arms.
Only final checkpoints are evaluated. Clean training has four arms: baseline, fixed DINOv2,
fixed random CNN, and DINOv2 with endpoint-aligned feature coordinates.
At 0.75 EV, the six arms are baseline, fixed DINOv2, fixed random CNN, selective
DINOv2, and the same-mass and permuted controls. These ten configurations yield
30 trained models.

A separate confirmation trains baseline, fixed DINOv2, and fixed random ViT for
eight paired seeds (46--53), giving 24 models at 0.75 EV. Within each seed,
the three arms share their initial student weights, augmented training batches,
and numerical precision. All models use the same 20-epoch schedule
and 66,340 optimizer updates. These independently trained models are analyzed
separately from the three-seed study.

The selective variant weights a correspondence by the distinctiveness of its
$3\times3$ feature neighborhood. The same-mass control replaces those weights by
their image-and-layer mean; the permuted control rearranges them among valid
locations. Both preserve the total weight computed from their own prediction.
They test whether spatial assignment improves on simply reducing the auxiliary
weight. Appendix~\ref{app:depth-selection} defines the rule.

KITTI evaluation uses all 697 Eigen images with Garg crop, per-image median scaling,
and an 80 m cap. Make3D uses 134 images, the specified center crop, median scaling,
and a 70 m cap. Additional clean-depth replications and the 27-run exposure matrix are
reported separately in Supplementary Sections~S8 and~S15.

\subsection{Evaluation and implementation}\label{sec:rigor}

End-point error (EPE) measures absolute disparity error for stereo and Euclidean
motion-vector error for flow. Depth absolute relative error is
$\mathrm{AbsRel}=N^{-1}\sum_i|\widehat D_i-D_i|/D_i$.
Here, $\widehat D_i$ and $D_i$ are predicted and reference depth at the $N$ valid
pixels. Lower values indicate better predictions. Relative changes compare the means of
paired runs with the stated baseline; negative changes indicate improvement.

The independently trained seed is the unit of inference. We report paired
differences, 95\% $t$ intervals, paired $t$ tests, and improving-seed counts.
The standardized paired effect is $d_z=\overline\delta/s_\delta$, where
$\overline\delta$ and $s_\delta$ are the mean and sample standard deviation of the
paired differences.
Exact two-sided sign-flip tests have minimum attainable values .0625 for five seeds
and .25 for three; eight seeds allow .0078125. Holm--Bonferroni correction~\citep{holm1979} covers the two planned
clean matched-exposure stereo contrasts and, separately, the six all-raw targets.
Flow fixes DINOv2 as primary; the four valid secondary targets receive a separate
Holm sensitivity analysis.

The three-seed depth study reports all 16 fixed contrasts, eight per dataset, with unadjusted intervals
from three seeds. The prespecified criteria for the selective variant were at least 2\% lower KITTI
error against fixed DINOv2, same-mass, and permuted controls, improvement over fixed
DINOv2 in every seed, and no more than 2\% Make3D degradation. Scene- and image-level
analyses describe where errors occur; they do not add independent training runs.

The eight-seed depth confirmation specifies two primary KITTI contrasts,
DINOv2 minus baseline and DINOv2 minus random ViT, with Holm correction across
the pair. Make3D uses a separate two-contrast secondary family. Seeds 49--53
form a predefined sensitivity subset, not an independent replication. The design
and analysis were fixed before endpoint evaluation.

\paragraph{Implementation.}
Experiments use single-GPU training on NVIDIA A100 or V100 hardware. The depth
confirmation uses mixed FP16 network computation with FP32 geometry, losses, and
optimizer state; evaluation is FP32. Frozen maps are precomputed for training,
and deployment retains the baseline architecture, inputs, and operations.

\paragraph{AI-assisted research and manuscript preparation.}
OpenAI Codex assisted with manuscript drafting and revision,
language editing, debugging of training and evaluation code,
experiment execution and monitoring, and preparation of analysis and visualization
scripts. The authors retain
responsibility for the study design, interpretation of the evidence, and final
manuscript.

\section{Results}\label{sec:results}

We compare each run with its
same-seed baseline using the statistical procedure in \cref{sec:rigor}. Unless stated
otherwise, error changes are relative and negative values indicate improvement.

\subsection{Stereo: retaining transferred geometry during self-supervised adaptation}\label{sec:stereo}

The drive-disjoint comparisons test whether a frozen field preserves geometry after
the KITTI-2015 drives are excluded from adaptation. The all-raw study then examines
the broader sensitivity to feature targets and training conditions.

\paragraph{Drive-disjoint result at 5,000 updates.}
The drive-disjoint comparison uses 5,000 updates
(\cref{tab:stereo-clean-5000}). Photometric
adaptation reaches 0.6967 ETH3D EPE, and DINOv2 reaches 0.6953. The paired difference is
$-0.00137$ EPE, or $-0.20\%$ between means, with 2/5 seeds improving (95\% CI
$[-0.0410,0.0383]$, paired $t$ $p=.928$, exact sign-flip $p=1.0$). Thus, the clean
5,000-update experiment does not reproduce the DINOv2 gain under all-raw adaptation.

A task-specific teacher formed from cached source disparities reaches 0.3401 EPE,
a 51.19\% reduction from the
paired photometric baseline, and improves all five seeds (95\% CI for the absolute
change $[-0.3944,-0.3189]$, paired $t$ $p=1.26\times10^{-5}$, exact sign-flip
$p=.0625$). It remains above the deterministic SceneFlow source reference at 0.2886.
On KITTI-2015, reported descriptively, DINOv2 changes the clean baseline by $-1.39\%$,
whereas the source-output teacher changes it by $-29.71\%$. When a strong task model
already supplies the needed geometry, its outputs are the more direct teacher in this
experiment.

\begin{table*}[!tp]
\centering
\caption{Drive-disjoint stereo adaptation at 5,000 updates. ETH3D is the fixed paired
endpoint; KITTI-2015 is descriptive. Means use seeds 40--44, except for the single
deterministic SceneFlow reference. Changes are relative to photometric adaptation.}
\label{tab:stereo-clean-5000}
\small
\begin{tabular}{lrrrl}
\toprule
Arm & ETH3D EPE & Change & Improved & KITTI EPE \\
\midrule
SceneFlow checkpoint & 0.2886 & --- & --- & 1.2112 \\
Photometric adaptation & 0.6967 & --- & --- & 1.6818 \\
$+$DINOv2 FM-Corr & 0.6953 & $-0.20\%$ & 2/5 & 1.6585 \\
Source-output distillation & \textbf{0.3401} & $\mathbf{-51.19\%}$ & 5/5 & \textbf{1.1821} \\
\bottomrule
\end{tabular}
\end{table*}

\begin{figure*}[!tp]
\centering
\includegraphics[width=0.98\linewidth]{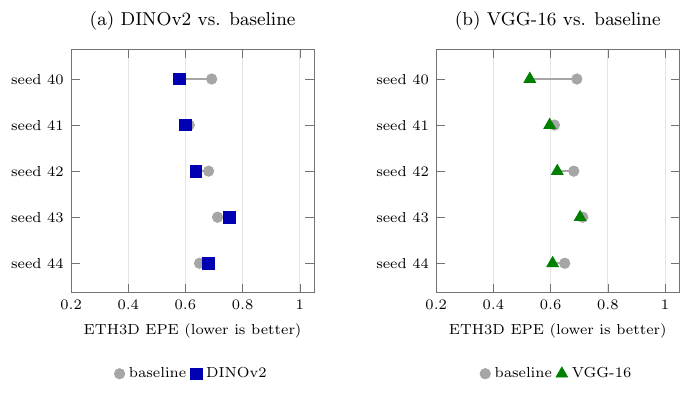}
\caption{Paired ETH3D results under drive-disjoint, exposure-matched stereo adaptation. DINOv2
has lower error in three of five seeds; VGG-16 has lower error in all five. The intervals
and the planned two-contrast Holm family are reported in
\cref{tab:stereo-matched-exposure}}
\label{fig:stereo-matched-exposure}
\end{figure*}

\paragraph{Drive-disjoint result at matched exposure.}
Removing drives changes how often each remaining pair is seen. The all-raw protocol
makes 3.7629 effective passes through 5,315 pairs, whereas 5,000 updates on 3,775 clean
pairs make 5.2980 passes. We therefore repeat the clean comparison at 3,551 updates, or
3.7626 passes. DINOv2 lowers mean ETH3D EPE from 0.6695 to 0.6505 ($-2.84\%$), with 3/5
seeds improving. Its interval crosses zero and the contrast is inconclusive (95\% CI
$[-0.0967,0.0587]$, Holm-adjusted $p=.534$). VGG-16 lowers the mean to 0.6114
($-8.67\%$) and improves all five seeds, but its interval and multiplicity-adjusted test
also remain inconclusive (95\% CI $[-0.1358,0.0197]$, raw $p=.107$, Holm $p=.213$;
exact sign-flip $p=.0625$). The observed direction therefore returns at matched repeat
exposure, more consistently for VGG-16
(\cref{tab:stereo-matched-exposure,fig:stereo-matched-exposure}).

\begin{table*}[!tp]
\centering
\caption{Drive-disjoint matched-exposure stereo result on ETH3D. All comparisons use
the fixed update-3,551 checkpoint and paired seeds 40--44. Negative changes mean lower
error. The two raw $p$-values form the planned Holm family.}
\label{tab:stereo-matched-exposure}
\resizebox{\linewidth}{!}{%
\begin{tabular}{lrrrrrrr}
\toprule
Arm & EPE & $\Delta$ EPE & 95\% CI & Improved & Raw paired $p$ & Holm $p$ & Exact sign-flip $p$ \\
\midrule
Photometric baseline & 0.6695 & --- & --- & --- & --- & --- & --- \\
$+$ DINOv2 FM-Corr & 0.6505 & $-0.0190$ & $[-0.0967, +0.0587]$ & 3/5 & 0.5343 & 0.5343 & 0.5625 \\
$+$ VGG-16 FM-Corr & 0.6114 & $-0.0581$ & $[-0.1358, +0.0197]$ & 5/5 & 0.1067 & 0.2134 & 0.0625 \\
\bottomrule
\end{tabular}%
}
\end{table*}

\begin{figure*}[!tp]
\centering
\includegraphics[width=\linewidth]{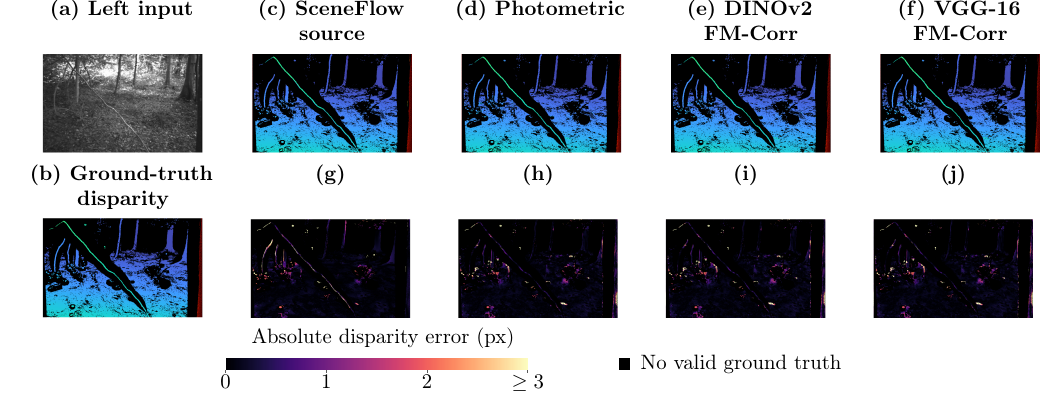}
\caption{Qualitative comparison under drive-disjoint, exposure-matched stereo adaptation.
The ETH3D forest scene and seed 42 were selected before evaluation. (a) Left input and (b) ground-truth
disparity. (c--f) Disparities predicted by the
deterministic SceneFlow source checkpoint, photometric baseline, DINOv2 FM-Corr, and
VGG-based FM-Corr, respectively. (g--j) Corresponding absolute-error maps for (c--f), shown
on the same 0--3-pixel scale. All disparity maps use the same scene-level color scale.
The source checkpoint is a reference, not an additional trained seed.
Input image and ground truth: ETH3D~\citep{schops2017eth3d},
\href{https://creativecommons.org/licenses/by-nc-sa/4.0/}{CC BY-NC-SA 4.0};
resized for display}
\label{fig:stereo-matched-qualitative}
\end{figure*}

On the descriptive endpoints, VGG-16 lowers mean EPE
on KITTI-2015 and on the fog and rain subsets of DrivingStereo, with all five seeds lower
on each EPE comparison. DINOv2 is nearly unchanged on KITTI-2015 and has higher means on
both weather subsets. These endpoints were not assigned confirmatory tests. The preselected ETH3D example in \cref{fig:stereo-matched-qualitative} shows the
corresponding disparity and error maps.

The clean schedules show smaller and less certain feature-loss effects than the
all-raw protocol, with the most consistent reductions from VGG-16.
A checkpoint-state control at 3,551 updates shows that restoring the source
BatchNorm3d statistics leaves the adapted baseline at 0.657 EPE, well above the
source model's 0.2885 in the same reevaluation. Keeping the source weights and
using adapted statistics leaves error near 0.285 across arms. Thus, the large transfer loss persists with
the adapted weights even after the original statistics are restored
(Supplementary Section~S16). The broader
study below examines sensitivity to the target and adaptation settings.

\paragraph{Target sensitivity under all-raw adaptation.}
The broader all-raw study shows how much the target and adaptation setting can
change the result. Photometric adaptation increases ETH3D EPE from the source
checkpoint's 0.2883 to 0.8152. DINOv2 reduces the adapted error to 0.7252, recovering
part of the lost transfer in all five seeds. The 11.0\% reduction is larger than
under either clean schedule. The adapted model still falls short of the source
checkpoint; the effect is retention within this adaptation regime.

Target choice matters (\cref{tab:stereo-ablation}). VGG-16, DINOv3, and DINOv2 pass
the six-target Holm criterion. MAE, EVA-02, and SigLIP remain inconclusive, so a large
pretrained representation does not automatically supply a useful training target.

\begin{table*}[!tp]
\centering
\caption{All-raw frozen-target ablation on ETH3D ($n=5$ seeds). Holm adjustment protects the
six-extractor family.}
\label{tab:stereo-ablation}
\small
\begin{tabular}{lrrrrl}
\toprule
Target & EPE & Change & Raw paired $p$ & Holm $p$ & Result \\
\midrule
VGG-16 & 0.657 & $\mathbf{-19.4\%}$ & 0.0003 & \textbf{0.0015} & helps \\
DINOv3 & 0.717 & $\mathbf{-12.0\%}$ & 0.0082 & \textbf{0.041} & helps \\
DINOv2 & 0.725 & $\mathbf{-11.0\%}$ & 0.0120 & \textbf{0.048} & helps \\
EVA-02 & 0.779 & $-4.4\%$ & 0.325 & 0.974 & inconclusive \\
MAE & 0.823 & $+0.9\%$ & 0.766 & 1.000 & inconclusive \\
SigLIP & 0.822 & $+0.9\%$ & 0.709 & 1.000 & inconclusive \\
Baseline & 0.815 & --- & --- & --- & --- \\
\bottomrule
\end{tabular}
\end{table*}

The supporting controls clarify that pattern. On the shared relative-weight grid,
VGG and DINOv3 improve with increasing weight, DINOv2 and EVA-02 have their lowest
observed error at the middle weight, and MAE and SigLIP worsen as weight increases.
Resampling DINOv2 to the common $12\times40$ grid retains 81.35\% of its native-grid
absolute reduction; the direct grid comparison is inconclusive.
The frozen random CNN and learned FeatureNet also reduce error in the three-seed
functional subset, showing that a spatially structured field can help without
foundation-model pretraining.

Source-output distillation gives the larger retention benefit in this regime as
well: 0.3572 EPE, compared with 0.7252 for DINOv2. The regional comparison does not
concentrate the gain in the lowest-texture quartile: its contrast with the
highest-texture quartile is inconclusive. DrivingStereo and RAFT-Stereo provide
supporting transfer and architecture checks. Supplementary Section~S16 reports
the complete numerical comparisons, seed plots, and dose responses.

\subsection{Optical flow: an additional correspondence cue beside motion labels}\label{sec:flow}

RAFT learns from ground-truth motion during Sintel finetuning. This experiment tests
whether FM-Corr adds a correspondence cue that improves transfer from synthetic
Sintel images to KITTI. KITTI labels are used only for evaluation.

DINOv2 final-block attention keys give a small but consistent improvement in this
transfer: zero-shot KITTI EPE falls from 3.952 to 3.850 ($-2.57\%$, paired $t$-test $p=.022$, exact sign-flip
$p=.0625$, 5/5 seeds; \cref{tab:flow} and Supplementary Figure~S7). The consistent reduction shows that the frozen target can add a useful
correspondence cue beside supervised motion labels in this synthetic-to-real setting.

The improvement varies across images and metrics. After averaging seeds, DINOv2
reduces EPE on 108 of the 200 KITTI pairs. KITTI Fl-all changes from 12.538\% to
12.459\%, while Sintel-final training-set EPE changes from 1.036 to 1.041.
Supplementary Section~S17 reports these additional endpoints and image-level variation.

The remaining targets form a heterogeneous sensitivity panel rather than a model
ranking: it mixes DINOv2 attention keys, other ViT block outputs, a VGG map, a shared
uncalibrated weight, and non-native SigLIP~2 preprocessing. DINOv2 is the fixed primary
test. The post-hoc mean across the five targets excluding SigLIP~2 falls by 1.63\% in all five seeds
($p=.0156$), but remains descriptive: no valid secondary survives the four-arm Holm
test.

\begin{table*}[!tp]
\centering
\caption{RAFT flow transfer after Sintel finetuning and zero-shot evaluation on KITTI
($n=5$ paired seeds; shared $\lambda=1.0$); lower EPE is better. DINOv2 keys is the
fixed primary comparison, and the remaining rows are heterogeneous sensitivity targets.
``Holm n.s.'' marks a raw paired test that
does not survive the four-target Holm correction; ``n.s.'' marks a raw paired test that
is not statistically clear.}
\label{tab:flow}
\small
\begin{tabular}{lrrrrl}
\toprule
Target/readout & KITTI EPE & Change & Raw paired $p$ & Paired $d_z$ & Role \\
\midrule
DINOv2 keys & 3.850 & $\mathbf{-2.57\%}$ & \textbf{0.022} & $-1.63$ & primary \\
VGG-16 & 3.888 & $-1.61\%$ & 0.031 & $-1.46$ & Holm n.s. \\
DINOv3 & 3.888 & $-1.61\%$ & 0.042 & $-1.32$ & Holm n.s. \\
SigLIP~2$^{a}$ & 3.888 & $-1.60\%$ & 0.105 & $-0.93$ & descriptive \\
MAE & 3.903 & $-1.23\%$ & 0.258 & $-0.59$ & n.s. \\
EVA-02 & 3.906 & $-1.15\%$ & 0.410 & $-0.41$ & n.s. \\
Baseline & 3.952 & --- & --- & --- & --- \\
\bottomrule
\end{tabular}
\vspace{2pt}

\parbox{0.94\linewidth}{\footnotesize $^{a}$Executed with ImageNet rather than
native SigLIP~2 normalization; excluded from multiplicity and family inference.}
\end{table*}

The random-CNN control tests whether a fixed random local field also improves flow
transfer. Random features
reduce EPE by 0.0304 ($-0.77\%$, $p=.093$, 4/5 seeds), whereas DINOv2 reduces it by
0.1016 ($p=.022$, 5/5). The direct DINOv2-minus-random difference is
$-0.0713$ EPE (95\% CI $[-0.1868,0.0443]$, paired $p=.162$; exact sign-flip
$p=.25$). DINOv2 has the larger mean reduction, but its direct comparison with the random
field remains inconclusive.

\flowresultsbarrier

\subsection{Monocular depth: pretrained features support a weakened objective}\label{sec:depth}

The 30-model study compares clean photometric training with a controlled
exposure change, using the same architecture and training budget across arms.
\Cref{tab:depth-calibrated} reports every configuration on KITTI and Make3D.
At 0.75 EV, fixed DINOv2 lowers KITTI AbsRel by 9.67\%, from 0.136274 to
0.123095. The random CNN reaches 0.128175. With three seeds, the direct
DINOv2--random contrast remains inconclusive, and the DINOv2--baseline comparison
does not survive a post hoc correction across the eight KITTI contrasts
(Supplementary Section~S7.1).

\begin{figure*}[!tp]
\centering
\includegraphics[width=0.98\linewidth]{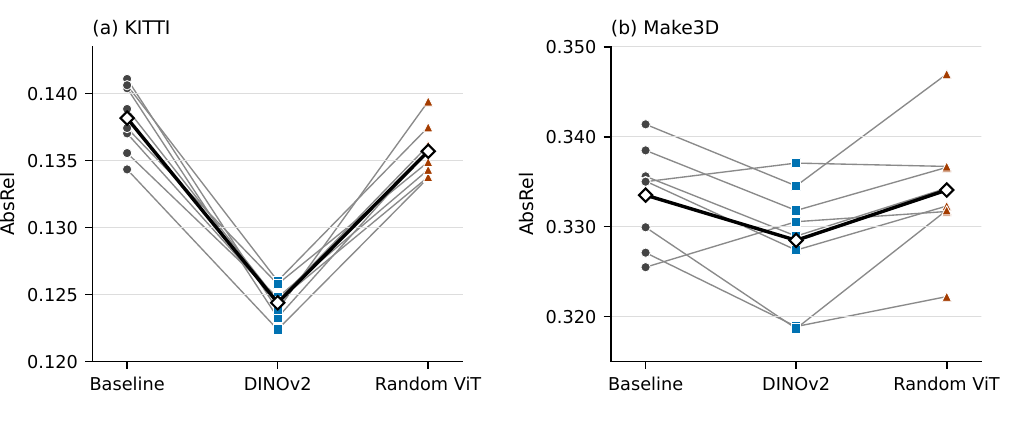}
\caption{Depth confirmation under the 0.75-EV photometric intervention. Each
thin line connects the three models trained with the same student seed; thick
black lines connect arm means. Lower AbsRel is better. KITTI shows a consistent
advantage for DINOv2 across all eight seeds, while the smaller Make3D changes vary
more across seeds. The panels use different vertical scales}
\label{fig:depth-confirmation}
\end{figure*}

The separate eight-seed study resolves the KITTI comparison with a random
transformer that matches DINOv2's architecture, feature grid, and layer readout.
After matching their initial weighted feature losses, DINOv2 lowers mean AbsRel
from 0.138168 to 0.124382 against baseline, a 9.98\% reduction, and from
0.135695 against the random ViT, an 8.34\% reduction
(\cref{tab:depth-confirmation}). Both differences favor DINOv2 in all eight seeds
(\cref{fig:depth-confirmation}). The paired differences are $-0.013787$
(95\% CI $[-0.015849,-0.011725]$) against baseline and $-0.011314$
($[-0.013095,-0.009532]$) against random ViT. Both have Holm-adjusted
$p=1.96\times10^{-6}$; exact sign-flip tests give $p=.0078125$.
The predefined five-seed subset retains both KITTI improvements
(Supplementary Section~S18).

Transfer to Make3D is smaller: DINOv2 reduces mean error by 1.51\% against
baseline and 1.67\% against random ViT. These secondary paired tests pass their
two-contrast Holm correction ($p=.0379$ and $.0282$), with improvement in six
and seven of eight seeds, respectively. The baseline comparison is less stable
under the exact sign-flip test ($p=.0547$), and neither contrast passes Holm
in the five-seed subset. The transfer evidence is therefore weaker than on KITTI.

Clean training gives a different answer. DINOv2 and baseline have almost identical
KITTI means, 0.114280 and 0.114310, respectively. Their paired difference is
$-0.000030$ with interval $[-0.003053,0.002994]$. Calibrated DINOv2 also does not
improve on the mean of the control with endpoint-aligned FM coordinates, 0.113875; that
paired difference is $+0.000405$ with interval $[-0.002497,0.003307]$. The coordinate
correction has little effect on clean KITTI error in this comparison.

\begin{table*}[!tp]
\centering
\caption{Three-seed calibrated Monodepth2 study: mean $\pm$ sample standard deviation of AbsRel
across seeds 46--48. Lower is better. All 30 models use aligned RGB reconstruction;
only the endpoint-aligned FM control uses that alternative feature-coordinate convention.
Exposure changes the photometric training objective; both test datasets remain clean.}
\label{tab:depth-calibrated}
\small
\begin{tabular}{llrr}
\toprule
Training & Arm & KITTI AbsRel & Make3D AbsRel \\
\midrule
Clean & Baseline & $0.114310\pm0.000911$ & $0.329847\pm0.002879$ \\
Clean & Fixed DINOv2 & $0.114280\pm0.001793$ & $0.325228\pm0.009352$ \\
Clean & Fixed random CNN & $0.113900\pm0.000887$ & $0.330472\pm0.003418$ \\
Clean & DINOv2, endpoint-aligned FM & $0.113875\pm0.000759$ & $0.331182\pm0.006628$ \\
\midrule
0.75 EV & Baseline & $0.136274\pm0.001988$ & $0.328766\pm0.007844$ \\
0.75 EV & Fixed DINOv2 & $0.123095\pm0.002609$ & $0.324156\pm0.005524$ \\
0.75 EV & Fixed random CNN & $0.128175\pm0.003944$ & $0.330683\pm0.007720$ \\
0.75 EV & Selective DINOv2 & $0.131494\pm0.000800$ & $0.334775\pm0.003669$ \\
0.75 EV & DINOv2, same mass & $0.131271\pm0.004286$ & $0.328747\pm0.013260$ \\
0.75 EV & DINOv2, permuted & $0.130470\pm0.003277$ & $0.326747\pm0.004204$ \\
\bottomrule
\end{tabular}
\end{table*}

\begin{table*}[!tp]
\centering
\caption{Depth confirmation at 0.75 EV: mean $\pm$ sample standard deviation of
AbsRel across eight paired seeds (24 models). The random ViT matches DINOv2's
architecture, preprocessing, grid, and selected blocks; its weight matches the
initial scalar feature-loss contribution. Lower is better.}
\label{tab:depth-confirmation}
\small
\begin{tabular}{lrr}
\toprule
Arm & KITTI AbsRel & Make3D AbsRel \\
\midrule
Baseline & $0.138168\pm0.002490$ & $0.333497\pm0.005527$ \\
Fixed DINOv2 & $0.124382\pm0.001212$ & $0.328471\pm0.006713$ \\
Fixed random ViT & $0.135695\pm0.001980$ & $0.334063\pm0.006910$ \\
\bottomrule
\end{tabular}
\end{table*}

In the three-seed study, local distinctiveness does not improve the fixed feature loss. The selective arm
reaches 0.131494 KITTI AbsRel, 6.82\% above fixed DINOv2, and is worse in all three
seeds. Its mean is also above the same-mass control, 0.131271, and the permuted
control, 0.130470. These two controls remove the proposed spatial assignment while
preserving the total weight at each arm's own prediction. The absence of an advantage
over them gives no evidence that the local-ambiguity weights identify more useful
training correspondences. The paired selective-minus-fixed difference is $+0.008400$
with interval $[-0.000066,+0.016866]$; the same-mass and permuted contrasts also include zero.
All 16 planned contrasts are reported in \cref{tab:depth-calibrated-contrasts}.

In that same three-seed study, fixed DINOv2 lowers the Make3D baseline mean by
about 1.40\% under both clean and medium-exposure training, but both paired intervals
include zero. Under medium exposure, the selective arm reaches 0.334775 compared with
0.324156 for fixed DINOv2, a 3.28\% increase. It therefore also exceeds the planned
2\% transfer-degradation limit. The selective variant meets none of the three
prespecified criteria.

The additional multi-architecture
ablation, 27-run exposure matrix, regional analysis, and constant-map trajectories
are reported in Supplementary Sections~S8 and~S10. The 1.50-EV collapse was
observed with endpoint-aligned feature sampling; the calibrated study does not test that exposure.

\subsection{Additional controls with strong training signals}\label{sec:dose}

The supporting saturation controls examine settings with another strong source of
correspondence information: adjacent-frame photometrics in ARFlow, synthetic
pretraining in SEA-RAFT, foundation features inside FlowSeek, and 200 ground-truth
disparity maps in supervised stereo. None shows a statistically clear additional
benefit from FM-Corr (Supplementary Section~S12). These controls extend the range of tested
settings; their differing architectures and objectives leave the cause of each null
effect open.

% ======================================================================
\section{Discussion}\label{sec:mechanism}

\subsection{Representation transfer through the loss}

FM-Corr transfers information through the comparison used to train geometry. The
external model supplies a feature field, and the geometric network learns to align
that field across views. This separates the capacity of the training representation
from the cost of the deployed estimator. A large extractor can guide a smaller network
without becoming one of its layers or inputs.

The usefulness of that comparison depends on the training signal around it. The stereo
experiments show substantial variation with the target, adaptation corpus, and repeat
exposure. The all-raw reductions become smaller and less certain under the
clean protocols. Flow provides a different setting: its DINOv2 gain occurs beside
supervised motion labels. Depth makes the role of the existing signal easier to inspect
by changing the photometric objective while preserving the network inputs.

A suitable task teacher supplies more direct information. Cached source disparities
reduce clean-protocol stereo error by 51.19\%, compared with 0.20\% for DINOv2
at the same 5,000-update endpoint. They specify the geometry to preserve, while FM-Corr supplies a
comparison from which geometry must be learned. This distinction explains the two
forms of supervision and provides a practical reason to test source outputs when a
strong task checkpoint is available.

\subsection{Photometric supervision and local weighting}

With clean adjacent frames, the photometric objective already provides an effective
depth-training signal: fixed DINOv2 changes KITTI error by only $-0.03\%$. At 0.75 EV,
the eight-seed confirmation reduces error by 9.98\%. Since exposure changes
the source copies used by the photometric loss and its identity mask, the additional cue helps compensate
for an unreliable RGB comparison while both networks and cached features receive clean
images.

Local distinctiveness alone is less useful for deciding where to apply that cue. A wrong
location can have a distinctive neighbor, so low local entropy need not indicate a
correct correspondence. Reducing a sample's weight also reduces the auxiliary's total
contribution. The same-mass and permuted controls test spatial assignment at this
reduced total weight. Across training, the selective rule retains a mean
weight of 0.46, with similar valid-feature coverage to the fixed arm (0.64 versus 0.65).
The selective variant improves on neither control and
has higher KITTI error than fixed DINOv2 in every seed. The fixed comparison is therefore
the simpler and better-performing choice in this experiment.

The 1.50-EV runs with endpoint-aligned sampling show a more severe failure: at $\lambda=.005$, predictions
converge to constant maps at disparity bounds. The tested feature losses preserve
neither spatial structure nor a recovery advantage in that condition. Repeating this
strong-exposure comparison with calibrated sampling would help determine how much of
the failure depends on the earlier coordinate convention.

\subsection{Assessing a feature target before training}

The variation among feature targets raises a practical question: can a measurement
made before training indicate which field will help? We examine initial feature
agreement, offline matching quality, and gradient magnitude in the six-target
all-raw stereo panel.

\begin{figure*}[!tp]
\centering
\includegraphics[width=0.9\linewidth]{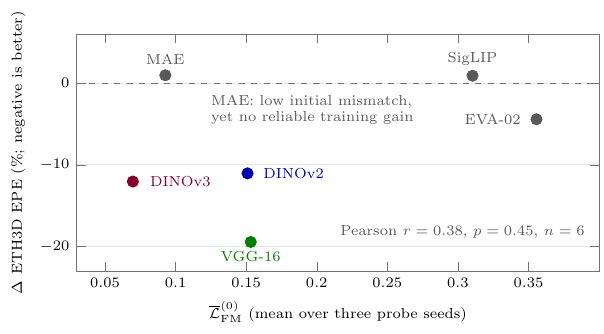}
\caption{All-raw analysis of initial cross-view feature agreement and the
ETH3D change. The horizontal axis averages the step-0 loss over probe seeds
$\{41,42,44\}$; the vertical axis is the relative change between five-seed EPE means.
Each point represents one tested target ($n=6$).
VGG-16, DINOv2, and DINOv3 pass the Holm-adjusted paired-$t$ criterion; the remaining targets are inconclusive. MAE has low initial mismatch but
no reliable training gain}
\label{fig:twoaxis}
\end{figure*}

EVA-02 and SigLIP have the largest initial feature loss, \Lfmzero, and neither
produces a statistically clear gain. Across the six targets, \Lfmzero has Pearson
correlation $r=.38$ ($p=.45$) with the signed relative stereo effect
(\cref{fig:twoaxis}).
MAE gives the clearest counterexample: it has low initial mismatch but no statistically
clear improvement. A possible explanation is that a feature field agrees at both
correct and nearby incorrect warps. Distinguishing these cases requires measuring how agreement changes
around the predicted location; a single loss value summarizes only its current match.

The offline probes measure epipolar similarity peakedness and coarse feature
matching across the five transformer targets. Both correlate with \Lfmzero
($|r|=.87$ and $.98$). However, matching accuracy allows a one-cell error,
approximately 14--16 input pixels. At MAE's resolution, its 96.7\% accuracy
compares with 94.0\% for a fixed one-cell disparity on the same sampled points.
This post-hoc check shows that high accuracy under this tolerance does not establish
fine correspondence precision (Supplementary Section~S14).

Gradient magnitude provides another possible explanation for differences among targets.
Matching scalar loss contributions does not match gradients with respect to predicted
geometry. At the frozen SceneFlow checkpoint, over all 200 KITTI 2015 pairs, the six
weighted loss values span only $1.23\times$, whereas the RMS gradient with respect to
disparity spans $2.39\times$ and the gradient over the 5.5M trained parameters spans
$3.02\times$ (Supplementary Table~S3).

Resampling shows that spatial resolution changes gradient magnitude:
resampling the two $14\times46$ targets to $12\times40$ reduces their disparity-gradient
RMS by 53--56\%. In the all-raw regime, training DINOv2 on that
common grid nevertheless preserves
81.35\% of its native-grid absolute reduction and improves all five baselines. The
retained reduction shows that the feature field remains useful after its resolution
and gradient magnitude decrease.

VGG has the smallest disparity
gradient and an intermediate parameter gradient, yet has the largest observed mean
ETH3D reduction. Across the six targets, correlations with that gain are $r=-.23$
($p=.66$) for the disparity gradient and $r=-.60$ ($p=.21$) for the parameter gradient.
These correlations describe the small panel. At one-third of DINOv2's reference weight,
the supporting comparison still improves all five seeds by 8.35\%. At this weight, DINOv2's
linearly scaled gradient remains below every target at its reference dose. Resolution
and gradient scale change how strongly a target acts during optimization; they are not
enough to tell us which target will help.

\subsection{What the random-feature controls show}

The functional controls test simpler sources of correspondence supervision
(Supplementary Table~S22). Under all-raw stereo adaptation, a frozen random CNN
and a jointly trained FeatureNet produce equal or larger mean reductions than DINOv2
in the three-seed subset. The random CNN supplies a spatially structured local field
without pretrained visual content. Such a field can therefore provide useful
correspondence supervision in this regime.

The random-CNN comparison in flow remains inconclusive and mixes architecture,
sampling, and loss-scale differences. The depth confirmation removes these
differences by comparing the same ViT-L/14 architecture, grid, and three block
outputs after calibrating the initial scalar feature-loss contribution. DINOv2
then improves KITTI error over the random ViT in every student seed. Pretrained
weights therefore contribute useful information beyond this matched random field
under the weakened photometric objective. The comparison holds one random
extractor initialization fixed and does not equalize feature-loss gradients.

\subsection{Training and deployment of external representations}

Keeping foundation features inside the predictor and using them only in the loss
serve different deployment needs. FlowSeek retains the features for each new image;
the RAFT experiment uses DINOv2 during training and then runs RAFT alone. The small
RAFT gain and the absence of a clear added benefit in the FlowSeek saturation control
are compatible with a second cue becoming redundant when similar information is
already available inside the model. Because the architectures and training protocols
differ, this remains an interpretation to test in a controlled comparison.

The training-only arrangement gives the external representation a flexible role. Its
size can exceed the deployment budget, and it can be replaced without redesigning the
geometric estimator. This is useful when an external model offers a suitable feature
comparison but lacks the task outputs needed for direct distillation.

% ======================================================================
\section{Guidance and limitations}\label{sec:limitations}

Teacher choice should start from the information available for the intended task.
When a strong source model predicts the required geometry, test its cached outputs:
source-output distillation was markedly stronger in the stereo comparisons. When the
external model supplies features, a small paired pilot can compare plausible fields
under the intended warp and training objective. DINOv2 provides a useful candidate
across tasks, VGG-16 gives the more consistent clean stereo pattern, and the random-CNN
control tests how much a simpler structured field contributes. For calibrated depth at
medium exposure, fixed DINOv2 is preferable to the tested local-weighting variant.

The main limits concern statistical precision and experimental scope. The clean
matched-exposure stereo contrasts use five paired seeds and remain inconclusive.
The depth confirmation uses eight seeds, while the clean and local-weighting
comparisons retain three. The exposure intervention alters both the photometric
objective and its identity mask while inputs and evaluation images remain clean;
it does not model corruption throughout a camera pipeline. Coordinate calibration
is evaluated in depth, while the other experiments retain their reported sampling
conventions.

Several comparisons would extend these findings. The strong-exposure collapse
needs a calibrated-sampling replication. The common-grid stereo intervention retains
differences in channel dimension and feature content; higher-resolution learned fields
may offer another useful comparison~\citep{huang2025loftup}. The target panel covers
single-view pretraining; frozen cross-view-pretrained fields remain untested. Our
output teacher preserves predictions from the student's initial checkpoint. Output
distillation remains open in matched-exposure stereo, flow, and calibrated depth, as
does comparison with independently pretrained task teachers.

% ======================================================================
\section{Conclusion}\label{sec:conclusion}

Training signals offer a way to improve geometry while preserving the estimator's
inference budget. FM-Corr compares frozen features through
disparity, optical flow, and depth-and-pose warps, while preserving the estimator's
original inputs, architecture, and inference cost.

The value of this comparison depends on the existing training signal. DINOv2 improves
flow transfer beside supervised motion labels and reduces the effect of a controlled
photometric deficit in depth. In the eight-seed depth comparison, it also improves
on a random transformer with matched architecture, sampling, and initial loss
contribution. Clean KITTI depth error remains essentially unchanged, and local
weighting does not improve the fixed target. Clean stereo effects remain
inconclusive, and Make3D transfer gains are smaller. The broader stereo study
shows sensitivity to the feature target and adaptation setting.

Cached source disparities are the stronger teacher in the tested stereo adaptation.
The practical choice therefore depends on both the learner's objective and what
the teacher can provide. FM-Corr offers a training-only option when an external
model supplies useful features but no suitable task predictions, allowing the
geometric estimator to operate within its existing inference budget.

% ======================================================================
\backmatter

\section*{Statements and Declarations}

\paragraph{Acknowledgements.}
The authors thank the Government of Jalisco for providing access to its NVIDIA
DGX A100 computing infrastructure.

\paragraph{Funding.}
This research received no specific financial support from public, commercial, or
not-for-profit funding agencies.

\paragraph{Competing interests.}
The authors declare no financial or non-financial competing interests relevant
to this work.

\paragraph{Author contributions.}
Sebasti\'an Salazar-Colores led the conceptualization and methodology, developed
the software, conducted the experiments, curated and analyzed the results,
performed validation and visualization, coordinated the project, and wrote the
original manuscript. Pedro Alfonso Ram\'irez-Pedraza, E.\ Ulises Moya-S\'anchez,
Juan Terven, and Thomas Batard contributed to critical review. Additional
coauthor contributions included discussion of the conceptual framing and
manuscript writing and revision.

\paragraph{Ethics approval and consent to participate.}
This study used existing computer-vision benchmark datasets, with no new participant
recruitment, collection of human-subject data, or animal experiments.

\paragraph{Consent for publication.}
Not applicable. This manuscript does not report individual participant records
or identifiable participant portraits.

\paragraph{Data availability.}
The benchmark datasets described in \cref{sec:datasets}, including KITTI, ETH3D,
DrivingStereo, Sintel, and Make3D, are available from their original providers
under their respective access and reuse conditions. Derived per-image and
per-scene evaluation arrays, trained-seed summaries, and the analyses supporting
the reported results are retained with the reproducibility materials described
below. The repository does not redistribute the original datasets.

\paragraph{Code and materials availability.}
The implementation, experimental protocols, run configurations, analysis scripts,
figure sources, and derived evaluation records are included in the reproducibility
materials. The repository is at
\url{https://github.com/ssalazarcolores/fm-corr}.
The repository is currently private; access to the code and reproducibility
materials can be requested from the corresponding author. Feature caches and
pretrained model weights are excluded; the scripts and manifests document their
sources and reconstruction.

% ======================================================================

\begin{appendices}
\renewcommand{\theHfigure}{appendix.\arabic{figure}}
\renewcommand{\theHtable}{appendix.\arabic{table}}
\renewcommand{\theHequation}{appendix.\arabic{equation}}
\section{Controls and paired depth contrasts}\label{app:details}

\begin{table*}[!tp]
\centering
\caption{All fixed depth contrasts. Differences are candidate minus control in
AbsRel; negative values favor the candidate. Intervals are paired 95\% $t$ intervals
with $n=3$ training seeds, unadjusted for multiplicity. Each dataset contributes eight contrasts; arm abbreviations are defined in the text.}
\label{tab:depth-calibrated-contrasts}
\small
\begin{tabular}{lllrr}
\toprule
Dataset & Training & Contrast & $\Delta$ AbsRel & 95\% interval \\
\midrule
KITTI & Clean & D$-$L & $+0.000405$ & $[-0.002497,+0.003307]$ \\
KITTI & Clean & D$-$B & $-0.000030$ & $[-0.003053,+0.002994]$ \\
KITTI & Clean & D$-$R & $+0.000380$ & $[-0.001916,+0.002675]$ \\
KITTI & 0.75 EV & D$-$B & $-0.013180$ & $[-0.023310,-0.003049]$ \\
KITTI & 0.75 EV & D$-$R & $-0.005081$ & $[-0.014251,+0.004089]$ \\
KITTI & 0.75 EV & S$-$D & $+0.008400$ & $[-0.000066,+0.016866]$ \\
KITTI & 0.75 EV & S$-$M & $+0.000223$ & $[-0.011823,+0.012269]$ \\
KITTI & 0.75 EV & S$-$P & $+0.001025$ & $[-0.009001,+0.011050]$ \\
\midrule
Make3D & Clean & D$-$L & $-0.005955$ & $[-0.016278,+0.004369]$ \\
Make3D & Clean & D$-$B & $-0.004620$ & $[-0.025023,+0.015784]$ \\
Make3D & Clean & D$-$R & $-0.005244$ & $[-0.023485,+0.012997]$ \\
Make3D & 0.75 EV & D$-$B & $-0.004610$ & $[-0.014901,+0.005682]$ \\
Make3D & 0.75 EV & D$-$R & $-0.006527$ & $[-0.013927,+0.000873]$ \\
Make3D & 0.75 EV & S$-$D & $+0.010619$ & $[-0.001602,+0.022839]$ \\
Make3D & 0.75 EV & S$-$M & $+0.006027$ & $[-0.018238,+0.030292]$ \\
Make3D & 0.75 EV & S$-$P & $+0.008027$ & $[+0.006521,+0.009533]$ \\
\bottomrule
\end{tabular}
\end{table*}

\subsection{Functional feature controls}

The random control is a four-block convolutional encoder with $3\times3$,
stride-2 convolutions, GroupNorm, GELU activations, and 64 output channels at
$1/16$ resolution. It is initialized once with seed 1234, frozen, and
$\ell_2$-normalized. Stereo and depth use this same fixed random-CNN encoder; flow
uses its equivalent cached single-map output. Repeating one random map through
the three-layer interface in depth does not create independent targets.

The learned stereo FeatureNet control uses the same four-block backbone and adds a
decoder trained with an L1 reconstruction term to prevent a constant representation.
Its correspondence term is evaluated on the same $12\times40$ grid and receives the
same reference weight as the fixed random-CNN control. This is a functional stereo
control, not a complete reimplementation or benchmark of every jointly learned
feature-metric method.

\subsection{Calibrated depth: local weighting and matched controls}\label{app:depth-selection}

The selective rule asks whether the projected location has a distinctive local feature
description. For a valid reference descriptor, let $c_k$ be its cosine similarity to
candidate $k$ in the $3\times3$ source-feature neighborhood at offsets
$\{-1,0,1\}^2$ in feature-cell units around the continuous predicted coordinate.
Candidates are sampled bilinearly without rounding. Only candidates with feature support
inside the source map are included. With $m$ valid candidates, we define
\begin{equation}
\begin{split}
p_k &= \frac{\exp(c_k/.1)}{\sum_{j=1}^{m}\exp(c_j/.1)},\qquad
H=-\sum_{k=1}^{m}p_k\log p_k,\\
a &= .25+.75\left(1-\frac{H}{\log m}\right),\qquad m\ge 2.
\end{split}
\label{eq:depth-selective}
\end{equation}
With fewer than two candidates, $a=.25$. Equal similarities produce maximal entropy
and the floor weight; a concentrated distribution gives a larger weight. The weight
is detached from both the features and predicted geometry. The original cosine
residual still propagates gradients through the warp. The weighted residual sum is
divided by the number of valid reference locations, not by the sum of weights.
The temperature .1, floor .25, radius one, layer selection, and $\lambda=.005$ were
fixed before training and were not changed after evaluation.

Fixed DINOv2 uses $a=1$. The same-mass control substitutes the mean valid weight in
each image and layer. The permuted control rearranges the weights among that image's
valid locations using an independent random stream. Both controls preserve the sum of
weights computed from their own current prediction. After optimization their
predictions can differ, so the controls do not enforce identical weight trajectories
across independently trained arms. Low entropy measures local distinctiveness, not
the probability that the projected point is geometrically correct.

\subsection{Calibrated depth contrasts}\label{app:depth-calibrated-details}

\Cref{tab:depth-calibrated-contrasts} reports all 16 fixed contrasts across seeds
46--48. B, D, R, and L denote baseline, fixed DINOv2, fixed random CNN, and DINOv2
with endpoint-aligned FM coordinates; S, M, and P denote selective, same-mass, and permuted
DINOv2. Each dataset endpoint is the per-image mean AbsRel. Intervals use the paired
differences across training seeds. The individual-seed values are provided in
Supplementary Table~S8.

\FloatBarrier
\end{appendices}

\makeatletter
\immediate\write\@auxout{\string\citation{ijcv_bibliography_settings}}
\makeatother
\bibliography{references}


\begin{thebibliography}{63}
\ifx \bisbn   \undefined \def \bisbn  #1{ISBN #1}\fi
\ifx \binits  \undefined \def \binits#1{#1}\fi
\ifx \bauthor  \undefined \def \bauthor#1{#1}\fi
\ifx \batitle  \undefined \def \batitle#1{#1}\fi
\ifx \bjtitle  \undefined \def \bjtitle#1{#1}\fi
\ifx \bvolume  \undefined \def \bvolume#1{\textbf{#1}}\fi
\ifx \byear  \undefined \def \byear#1{#1}\fi
\ifx \bissue  \undefined \def \bissue#1{#1}\fi
\ifx \bfpage  \undefined \def \bfpage#1{#1}\fi
\ifx \blpage  \undefined \def \blpage #1{#1}\fi
\ifx \burl  \undefined \def \burl#1{\textsf{#1}}\fi
\ifx \doiurl  \undefined \def \doiurl#1{\url{https://doi.org/#1}}\fi
\ifx \betal  \undefined \def \betal{\textit{et al.}}\fi
\ifx \binstitute  \undefined \def \binstitute#1{#1}\fi
\ifx \binstitutionaled  \undefined \def \binstitutionaled#1{#1}\fi
\ifx \bctitle  \undefined \def \bctitle#1{#1}\fi
\ifx \beditor  \undefined \def \beditor#1{#1}\fi
\ifx \bpublisher  \undefined \def \bpublisher#1{#1}\fi
\ifx \bbtitle  \undefined \def \bbtitle#1{#1}\fi
\ifx \bedition  \undefined \def \bedition#1{#1}\fi
\ifx \bseriesno  \undefined \def \bseriesno#1{#1}\fi
\ifx \blocation  \undefined \def \blocation#1{#1}\fi
\ifx \bsertitle  \undefined \def \bsertitle#1{#1}\fi
\ifx \bsnm \undefined \def \bsnm#1{#1}\fi
\ifx \bsuffix \undefined \def \bsuffix#1{#1}\fi
\ifx \bparticle \undefined \def \bparticle#1{#1}\fi
\ifx \barticle \undefined \def \barticle#1{#1}\fi
\bibcommenthead
\ifx \bconfdate \undefined \def \bconfdate #1{#1}\fi
\ifx \botherref \undefined \def \botherref #1{#1}\fi
\ifx \url \undefined \def \url#1{\textsf{#1}}\fi
\ifx \bchapter \undefined \def \bchapter#1{#1}\fi
\ifx \bbook \undefined \def \bbook#1{#1}\fi
\ifx \bcomment \undefined \def \bcomment#1{#1}\fi
\ifx \oauthor \undefined \def \oauthor#1{#1}\fi
\ifx \citeauthoryear \undefined \def \citeauthoryear#1{#1}\fi
\ifx \endbibitem  \undefined \def \endbibitem {}\fi
\ifx \bconflocation  \undefined \def \bconflocation#1{#1}\fi
\ifx \arxivurl  \undefined \def \arxivurl#1{\textsf{#1}}\fi
\csname PreBibitemsHook\endcsname

%%% 1
\bibitem[\protect\citeauthoryear{An et~al.}{2025}]{an2025crossview}
\begin{bchapter}
\bauthor{\bsnm{An}, \binits{H.}},
\bauthor{\bsnm{Kim}, \binits{J.H.}},
\bauthor{\bsnm{Park}, \binits{S.}},
\bauthor{\bsnm{Jung}, \binits{J.}},
\bauthor{\bsnm{Han}, \binits{J.}},
\bauthor{\bsnm{Hong}, \binits{S.}},
\bauthor{\bsnm{Kim}, \binits{S.}}:
\bctitle{Cross-view completion models are zero-shot correspondence estimators}.
In: \bbtitle{IEEE/CVF Conference on Computer Vision and Pattern Recognition
  (CVPR)},
pp. \bfpage{1103}--\blpage{1115}
(\byear{2025}).
\doiurl{10.1109/cvpr52734.2025.00111}
\end{bchapter}
\endbibitem

%%% 2
\bibitem[\protect\citeauthoryear{Butler et~al.}{2012}]{butler2012sintel}
\begin{bchapter}
\bauthor{\bsnm{Butler}, \binits{D.J.}},
\bauthor{\bsnm{Wulff}, \binits{J.}},
\bauthor{\bsnm{Stanley}, \binits{G.B.}},
\bauthor{\bsnm{Black}, \binits{M.J.}}:
\bctitle{A naturalistic open source movie for optical flow evaluation}.
In: \bbtitle{European Conference on Computer Vision (ECCV)}
(\byear{2012}).
\doiurl{10.1007/978-3-642-33783-3_44}
\end{bchapter}
\endbibitem

%%% 3
\bibitem[\protect\citeauthoryear{Chen et~al.}{2022}]{chen2022daus}
\begin{bchapter}
\bauthor{\bsnm{Chen}, \binits{X.}},
\bauthor{\bsnm{Xiong}, \binits{Z.}},
\bauthor{\bsnm{Cheng}, \binits{Z.}},
\bauthor{\bsnm{Peng}, \binits{J.}},
\bauthor{\bsnm{Zhang}, \binits{Y.}},
\bauthor{\bsnm{Zha}, \binits{Z.-J.}}:
\bctitle{Degradation-agnostic correspondence from resolution-asymmetric
  stereo}.
In: \bbtitle{IEEE/CVF Conference on Computer Vision and Pattern Recognition
  (CVPR)}
(\byear{2022}).
\doiurl{10.1109/cvpr52688.2022.01262}
\end{bchapter}
\endbibitem

%%% 4
\bibitem[\protect\citeauthoryear{Dosovitskiy
  et~al.}{2015}]{dosovitskiy2015flownet}
\begin{bchapter}
\bauthor{\bsnm{Dosovitskiy}, \binits{A.}},
\bauthor{\bsnm{Fischer}, \binits{P.}},
\bauthor{\bsnm{Ilg}, \binits{E.}},
\bauthor{\bsnm{H{\"a}usser}, \binits{P.}},
\bauthor{\bsnm{Haz{\i}rbas}, \binits{C.}},
\bauthor{\bsnm{Golkov}, \binits{V.}},
\bauthor{\bsnm{Smagt}, \binits{P.}},
\bauthor{\bsnm{Cremers}, \binits{D.}},
\bauthor{\bsnm{Brox}, \binits{T.}}:
\bctitle{{FlowNet}: Learning optical flow with convolutional networks}.
In: \bbtitle{IEEE International Conference on Computer Vision (ICCV)},
pp. \bfpage{2758}--\blpage{2766}
(\byear{2015}).
\doiurl{10.1109/iccv.2015.316}
\end{bchapter}
\endbibitem

%%% 5
\bibitem[\protect\citeauthoryear{Edstedt et~al.}{2024}]{edstedt2024roma}
\begin{bchapter}
\bauthor{\bsnm{Edstedt}, \binits{J.}},
\bauthor{\bsnm{Sun}, \binits{Q.}},
\bauthor{\bsnm{B{\"o}kman}, \binits{G.}},
\bauthor{\bsnm{Wadenb{\"a}ck}, \binits{M.}},
\bauthor{\bsnm{Felsberg}, \binits{M.}}:
\bctitle{{RoMa}: Robust dense feature matching}.
In: \bbtitle{IEEE/CVF Conference on Computer Vision and Pattern Recognition
  (CVPR)},
pp. \bfpage{19790}--\blpage{19800}
(\byear{2024}).
\doiurl{10.1109/CVPR52733.2024.01871}
\end{bchapter}
\endbibitem

%%% 6
\bibitem[\protect\citeauthoryear{Eigen et~al.}{2014}]{eigen2014depth}
\begin{bchapter}
\bauthor{\bsnm{Eigen}, \binits{D.}},
\bauthor{\bsnm{Puhrsch}, \binits{C.}},
\bauthor{\bsnm{Fergus}, \binits{R.}}:
\bctitle{Depth map prediction from a single image using a multi-scale deep
  network}.
In: \bbtitle{Advances in Neural Information Processing Systems (NeurIPS)},
vol. \bseriesno{27}
(\byear{2014})
\end{bchapter}
\endbibitem

%%% 7
\bibitem[\protect\citeauthoryear{El~Banani et~al.}{2024}]{elbanani2024probe3d}
\begin{bchapter}
\bauthor{\bsnm{El~Banani}, \binits{M.}},
\bauthor{\bsnm{Raj}, \binits{A.}},
\bauthor{\bsnm{Maninis}, \binits{K.-K.}},
\bauthor{\bsnm{Kar}, \binits{A.}},
\bauthor{\bsnm{Li}, \binits{Y.}},
\bauthor{\bsnm{Rubinstein}, \binits{M.}},
\bauthor{\bsnm{Sun}, \binits{D.}},
\bauthor{\bsnm{Guibas}, \binits{L.}},
\bauthor{\bsnm{Johnson}, \binits{J.}},
\bauthor{\bsnm{Jampani}, \binits{V.}}:
\bctitle{Probing the {3D} awareness of visual foundation models}.
In: \bbtitle{IEEE/CVF Conference on Computer Vision and Pattern Recognition
  (CVPR)},
pp. \bfpage{21795}--\blpage{21806}
(\byear{2024}).
\doiurl{10.1109/cvpr52733.2024.02059}
\end{bchapter}
\endbibitem

%%% 8
\bibitem[\protect\citeauthoryear{Fang et~al.}{2024}]{fang2023eva02}
\begin{barticle}
\bauthor{\bsnm{Fang}, \binits{Y.}},
\bauthor{\bsnm{Sun}, \binits{Q.}},
\bauthor{\bsnm{Wang}, \binits{X.}},
\bauthor{\bsnm{Huang}, \binits{T.}},
\bauthor{\bsnm{Wang}, \binits{X.}},
\bauthor{\bsnm{Cao}, \binits{Y.}}:
\batitle{{EVA-02}: A visual representation for neon genesis}.
\bjtitle{Image and Vision Computing}
\bvolume{149},
\bfpage{105171}
(\byear{2024})
\doiurl{10.1016/j.imavis.2024.105171}
\end{barticle}
\endbibitem

%%% 9
\bibitem[\protect\citeauthoryear{Garg et~al.}{2016}]{garg2016unsupervised}
\begin{bchapter}
\bauthor{\bsnm{Garg}, \binits{R.}},
\bauthor{\bsnm{Kumar}, \binits{B.G.V.}},
\bauthor{\bsnm{Carneiro}, \binits{G.}},
\bauthor{\bsnm{Reid}, \binits{I.}}:
\bctitle{Unsupervised {CNN} for single view depth estimation: Geometry to the
  rescue}.
In: \bbtitle{European Conference on Computer Vision (ECCV)},
pp. \bfpage{740}--\blpage{756}
(\byear{2016}).
\doiurl{10.1007/978-3-319-46484-8_45}
\end{bchapter}
\endbibitem

%%% 10
\bibitem[\protect\citeauthoryear{Geiger et~al.}{2012}]{geiger2012kitti}
\begin{bchapter}
\bauthor{\bsnm{Geiger}, \binits{A.}},
\bauthor{\bsnm{Lenz}, \binits{P.}},
\bauthor{\bsnm{Urtasun}, \binits{R.}}:
\bctitle{Are we ready for autonomous driving? {The} {KITTI} vision benchmark
  suite}.
In: \bbtitle{IEEE Conference on Computer Vision and Pattern Recognition (CVPR)}
(\byear{2012}).
\doiurl{10.1109/cvpr.2012.6248074}
\end{bchapter}
\endbibitem

%%% 11
\bibitem[\protect\citeauthoryear{Godard et~al.}{2017}]{godard2017monodepth}
\begin{bchapter}
\bauthor{\bsnm{Godard}, \binits{C.}},
\bauthor{\bsnm{Mac~Aodha}, \binits{O.}},
\bauthor{\bsnm{Brostow}, \binits{G.J.}}:
\bctitle{Unsupervised monocular depth estimation with left-right consistency}.
In: \bbtitle{IEEE Conference on Computer Vision and Pattern Recognition (CVPR)}
(\byear{2017}).
\doiurl{10.1109/cvpr.2017.699}
\end{bchapter}
\endbibitem

%%% 12
\bibitem[\protect\citeauthoryear{Godard et~al.}{2019}]{godard2019monodepth2}
\begin{bchapter}
\bauthor{\bsnm{Godard}, \binits{C.}},
\bauthor{\bsnm{Mac~Aodha}, \binits{O.}},
\bauthor{\bsnm{Firman}, \binits{M.}},
\bauthor{\bsnm{Brostow}, \binits{G.J.}}:
\bctitle{Digging into self-supervised monocular depth estimation}.
In: \bbtitle{IEEE/CVF International Conference on Computer Vision (ICCV)}
(\byear{2019}).
\doiurl{10.1109/iccv.2019.00393}
\end{bchapter}
\endbibitem

%%% 13
\bibitem[\protect\citeauthoryear{He et~al.}{2022}]{he2022mae}
\begin{bchapter}
\bauthor{\bsnm{He}, \binits{K.}},
\bauthor{\bsnm{Chen}, \binits{X.}},
\bauthor{\bsnm{Xie}, \binits{S.}},
\bauthor{\bsnm{Li}, \binits{Y.}},
\bauthor{\bsnm{Doll{\'a}r}, \binits{P.}},
\bauthor{\bsnm{Girshick}, \binits{R.}}:
\bctitle{Masked autoencoders are scalable vision learners}.
In: \bbtitle{IEEE/CVF Conference on Computer Vision and Pattern Recognition
  (CVPR)}
(\byear{2022}).
\doiurl{10.1109/cvpr52688.2022.01553}
\end{bchapter}
\endbibitem

%%% 14
\bibitem[\protect\citeauthoryear{Hinton et~al.}{2015}]{hinton2015distilling}
\begin{barticle}
\bauthor{\bsnm{Hinton}, \binits{G.}},
\bauthor{\bsnm{Vinyals}, \binits{O.}},
\bauthor{\bsnm{Dean}, \binits{J.}}:
\batitle{Distilling the knowledge in a neural network}.
\bjtitle{arXiv preprint arXiv:1503.02531}
(\byear{2015})
\doiurl{10.48550/arXiv.1503.02531}
\end{barticle}
\endbibitem

%%% 15
\bibitem[\protect\citeauthoryear{Holm}{1979}]{holm1979}
\begin{barticle}
\bauthor{\bsnm{Holm}, \binits{S.}}:
\batitle{A simple sequentially rejective multiple test procedure}.
\bjtitle{Scandinavian Journal of Statistics}
\bvolume{6}(\bissue{2}),
\bfpage{65}--\blpage{70}
(\byear{1979})
\end{barticle}
\endbibitem

%%% 16
\bibitem[\protect\citeauthoryear{Huang et~al.}{2025}]{huang2025loftup}
\begin{bchapter}
\bauthor{\bsnm{Huang}, \binits{H.}},
\bauthor{\bsnm{Chen}, \binits{A.}},
\bauthor{\bsnm{Havrylov}, \binits{V.}},
\bauthor{\bsnm{Geiger}, \binits{A.}},
\bauthor{\bsnm{Zhang}, \binits{D.}}:
\bctitle{{LoftUp}: Learning a coordinate-based feature upsampler for vision
  foundation models}.
In: \bbtitle{IEEE/CVF International Conference on Computer Vision (ICCV)},
pp. \bfpage{9913}--\blpage{9923}
(\byear{2025}).
\doiurl{10.1109/iccv51701.2025.00924}
\end{bchapter}
\endbibitem

%%% 17
\bibitem[\protect\citeauthoryear{Im et~al.}{2020}]{im2020unsupflow}
\begin{bchapter}
\bauthor{\bsnm{Im}, \binits{W.}},
\bauthor{\bsnm{Kim}, \binits{T.-K.}},
\bauthor{\bsnm{Yoon}, \binits{S.-E.}}:
\bctitle{Unsupervised learning of optical flow with deep feature similarity}.
In: \bbtitle{European Conference on Computer Vision (ECCV)},
pp. \bfpage{172}--\blpage{188}
(\byear{2020}).
\doiurl{10.1007/978-3-030-58586-0_11}
\end{bchapter}
\endbibitem

%%% 18
\bibitem[\protect\citeauthoryear{Johnson et~al.}{2016}]{johnson2016perceptual}
\begin{bchapter}
\bauthor{\bsnm{Johnson}, \binits{J.}},
\bauthor{\bsnm{Alahi}, \binits{A.}},
\bauthor{\bsnm{Fei-Fei}, \binits{L.}}:
\bctitle{Perceptual losses for real-time style transfer and super-resolution}.
In: \bbtitle{European Conference on Computer Vision (ECCV)}
(\byear{2016}).
\doiurl{10.1007/978-3-319-46475-6_43}
\end{bchapter}
\endbibitem

%%% 19
\bibitem[\protect\citeauthoryear{Li and
  Hoiem}{2016}]{li2016learningwithoutforgetting}
\begin{bchapter}
\bauthor{\bsnm{Li}, \binits{Z.}},
\bauthor{\bsnm{Hoiem}, \binits{D.}}:
\bctitle{Learning without forgetting}.
In: \bbtitle{European Conference on Computer Vision (ECCV)},
pp. \bfpage{614}--\blpage{629}
(\byear{2016}).
\doiurl{10.1007/978-3-319-46493-0_37}
\end{bchapter}
\endbibitem

%%% 20
\bibitem[\protect\citeauthoryear{Lindenberger
  et~al.}{2021}]{lindenberger2021pixelperfect}
\begin{bchapter}
\bauthor{\bsnm{Lindenberger}, \binits{P.}},
\bauthor{\bsnm{Sarlin}, \binits{P.-E.}},
\bauthor{\bsnm{Larsson}, \binits{V.}},
\bauthor{\bsnm{Pollefeys}, \binits{M.}}:
\bctitle{Pixel-perfect structure-from-motion with featuremetric refinement}.
In: \bbtitle{IEEE/CVF International Conference on Computer Vision (ICCV)},
pp. \bfpage{5987}--\blpage{5997}
(\byear{2021}).
\doiurl{10.1109/ICCV48922.2021.00593}
\end{bchapter}
\endbibitem

%%% 21
\bibitem[\protect\citeauthoryear{Liu et~al.}{2024}]{liu2024monovifi}
\begin{bchapter}
\bauthor{\bsnm{Liu}, \binits{J.}},
\bauthor{\bsnm{Kong}, \binits{L.}},
\bauthor{\bsnm{Li}, \binits{B.}},
\bauthor{\bsnm{Wang}, \binits{Z.}},
\bauthor{\bsnm{Gu}, \binits{H.}},
\bauthor{\bsnm{Chen}, \binits{J.}}:
\bctitle{{Mono-ViFI}: A unified learning framework for self-supervised single-
  and multi-frame monocular depth estimation}.
In: \bbtitle{European Conference on Computer Vision (ECCV)}
(\byear{2024}).
\doiurl{10.1007/978-3-031-72995-9_6}
\end{bchapter}
\endbibitem

%%% 22
\bibitem[\protect\citeauthoryear{Liu et~al.}{2025}]{liu2025mindgap}
\begin{bchapter}
\bauthor{\bsnm{Liu}, \binits{Y.}},
\bauthor{\bsnm{Fu}, \binits{J.}},
\bauthor{\bsnm{Wu}, \binits{Y.}},
\bauthor{\bsnm{Wu}, \binits{K.}},
\bauthor{\bsnm{Li}, \binits{P.}},
\bauthor{\bsnm{Wu}, \binits{J.}},
\bauthor{\bsnm{Zhou}, \binits{S.}},
\bauthor{\bsnm{Xin}, \binits{J.}}:
\bctitle{Mind the gap: Aligning vision foundation models to image feature
  matching}.
In: \bbtitle{IEEE/CVF International Conference on Computer Vision (ICCV)},
pp. \bfpage{20313}--\blpage{20323}
(\byear{2025}).
\doiurl{10.1109/iccv51701.2025.01889}
\end{bchapter}
\endbibitem

%%% 23
\bibitem[\protect\citeauthoryear{Lopez-Paz
  et~al.}{2016}]{lopezpaz2016distillation}
\begin{bchapter}
\bauthor{\bsnm{Lopez-Paz}, \binits{D.}},
\bauthor{\bsnm{Bottou}, \binits{L.}},
\bauthor{\bsnm{Sch{\"o}lkopf}, \binits{B.}},
\bauthor{\bsnm{Vapnik}, \binits{V.}}:
\bctitle{Unifying distillation and privileged information}.
In: \bbtitle{International Conference on Learning Representations (ICLR)}
(\byear{2016}).
\burl{https://arxiv.org/abs/1511.03643}
\end{bchapter}
\endbibitem

%%% 24
\bibitem[\protect\citeauthoryear{Mayer et~al.}{2016}]{mayer2016sceneflow}
\begin{bchapter}
\bauthor{\bsnm{Mayer}, \binits{N.}},
\bauthor{\bsnm{Ilg}, \binits{E.}},
\bauthor{\bsnm{H{\"a}usser}, \binits{P.}},
\bauthor{\bsnm{Fischer}, \binits{P.}},
\bauthor{\bsnm{Cremers}, \binits{D.}},
\bauthor{\bsnm{Dosovitskiy}, \binits{A.}},
\bauthor{\bsnm{Brox}, \binits{T.}}:
\bctitle{A large dataset to train convolutional networks for disparity, optical
  flow, and scene flow estimation}.
In: \bbtitle{IEEE Conference on Computer Vision and Pattern Recognition (CVPR)}
(\byear{2016}).
\doiurl{10.1109/cvpr.2016.438}
\end{bchapter}
\endbibitem

%%% 25
\bibitem[\protect\citeauthoryear{Meister et~al.}{2018}]{meister2018unflow}
\begin{bchapter}
\bauthor{\bsnm{Meister}, \binits{S.}},
\bauthor{\bsnm{Hur}, \binits{J.}},
\bauthor{\bsnm{Roth}, \binits{S.}}:
\bctitle{{UnFlow}: Unsupervised learning of optical flow with a bidirectional
  census loss}.
In: \bbtitle{AAAI Conference on Artificial Intelligence}
(\byear{2018}).
\doiurl{10.1609/aaai.v32i1.12276}
\end{bchapter}
\endbibitem

%%% 26
\bibitem[\protect\citeauthoryear{Menze and Geiger}{2015}]{menze2015object}
\begin{bchapter}
\bauthor{\bsnm{Menze}, \binits{M.}},
\bauthor{\bsnm{Geiger}, \binits{A.}}:
\bctitle{Object scene flow for autonomous vehicles}.
In: \bbtitle{Proceedings of the IEEE Conference on Computer Vision and Pattern
  Recognition (CVPR)},
pp. \bfpage{3061}--\blpage{3070}
(\byear{2015}).
\doiurl{10.1109/cvpr.2015.7298925}
\end{bchapter}
\endbibitem

%%% 27
\bibitem[\protect\citeauthoryear{Oquab et~al.}{2024}]{oquab2024dinov2}
\begin{botherref}
\oauthor{\bsnm{Oquab}, \binits{M.}},
\oauthor{\bsnm{Darcet}, \binits{T.}},
\oauthor{\bsnm{Moutakanni}, \binits{T.}},
\oauthor{\bsnm{Vo}, \binits{H.V.}},
\oauthor{\bsnm{Szafraniec}, \binits{M.}},
\oauthor{\bsnm{Khalidov}, \binits{V.}},
\oauthor{\bsnm{Fernandez}, \binits{P.}},
\oauthor{\bsnm{Haziza}, \binits{D.}},
\oauthor{\bsnm{Massa}, \binits{F.}},
\oauthor{\bsnm{El-Nouby}, \binits{A.}},
\oauthor{\bsnm{Assran}, \binits{M.}},
\oauthor{\bsnm{Ballas}, \binits{N.}},
\oauthor{\bsnm{Galuba}, \binits{W.}},
\oauthor{\bsnm{Howes}, \binits{R.}},
\oauthor{\bsnm{Huang}, \binits{P.-Y.}},
\oauthor{\bsnm{Li}, \binits{S.-W.}},
\oauthor{\bsnm{Misra}, \binits{I.}},
\oauthor{\bsnm{Rabbat}, \binits{M.}},
\oauthor{\bsnm{Sharma}, \binits{V.}},
\oauthor{\bsnm{Synnaeve}, \binits{G.}},
\oauthor{\bsnm{Xu}, \binits{H.}},
\oauthor{\bsnm{J{\'e}gou}, \binits{H.}},
\oauthor{\bsnm{Mairal}, \binits{J.}},
\oauthor{\bsnm{Labatut}, \binits{P.}},
\oauthor{\bsnm{Joulin}, \binits{A.}},
\oauthor{\bsnm{Bojanowski}, \binits{P.}}:
{DINOv2}: Learning robust visual features without supervision.
\textit{Transactions on Machine Learning Research (TMLR)}
(2024)
\end{botherref}
\endbibitem

%%% 28
\bibitem[\protect\citeauthoryear{Poggi and
  Tosi}{2024}]{poggi2024federatedstereo}
\begin{bchapter}
\bauthor{\bsnm{Poggi}, \binits{M.}},
\bauthor{\bsnm{Tosi}, \binits{F.}}:
\bctitle{Federated online adaptation for deep stereo}.
In: \bbtitle{IEEE/CVF Conference on Computer Vision and Pattern Recognition
  (CVPR)},
pp. \bfpage{20165}--\blpage{20175}
(\byear{2024}).
\doiurl{10.1109/cvpr52733.2024.01906}
\end{bchapter}
\endbibitem

%%% 29
\bibitem[\protect\citeauthoryear{Poggi and Tosi}{2025}]{poggi2025flowseek}
\begin{bchapter}
\bauthor{\bsnm{Poggi}, \binits{M.}},
\bauthor{\bsnm{Tosi}, \binits{F.}}:
\bctitle{{FlowSeek}: Optical flow made easier with depth foundation models and
  motion bases}.
In: \bbtitle{IEEE/CVF International Conference on Computer Vision (ICCV)},
pp. \bfpage{5667}--\blpage{5679}
(\byear{2025}).
\doiurl{10.1109/ICCV51701.2025.00537}
\end{bchapter}
\endbibitem

%%% 30
\bibitem[\protect\citeauthoryear{Saxena et~al.}{2009}]{saxena2009make3d}
\begin{barticle}
\bauthor{\bsnm{Saxena}, \binits{A.}},
\bauthor{\bsnm{Sun}, \binits{M.}},
\bauthor{\bsnm{Ng}, \binits{A.Y.}}:
\batitle{{Make3D}: Learning {3D} scene structure from a single still image}.
\bjtitle{\textit{IEEE Transactions on Pattern Analysis and Machine Intelligence
  (TPAMI)}}
\bvolume{31}(\bissue{5}),
\bfpage{824}--\blpage{840}
(\byear{2009})
\doiurl{10.1109/tpami.2008.132}
\end{barticle}
\endbibitem

%%% 31
\bibitem[\protect\citeauthoryear{Sch{\"o}ps et~al.}{2017}]{schops2017eth3d}
\begin{bchapter}
\bauthor{\bsnm{Sch{\"o}ps}, \binits{T.}},
\bauthor{\bsnm{Sch{\"o}nberger}, \binits{J.L.}},
\bauthor{\bsnm{Galliani}, \binits{S.}},
\bauthor{\bsnm{Sattler}, \binits{T.}},
\bauthor{\bsnm{Schindler}, \binits{K.}},
\bauthor{\bsnm{Pollefeys}, \binits{M.}},
\bauthor{\bsnm{Geiger}, \binits{A.}}:
\bctitle{A multi-view stereo benchmark with high-resolution images and
  multi-camera videos}.
In: \bbtitle{IEEE Conference on Computer Vision and Pattern Recognition (CVPR)}
(\byear{2017}).
\doiurl{10.1109/cvpr.2017.272}
\end{bchapter}
\endbibitem

%%% 32
\bibitem[\protect\citeauthoryear{Shu et~al.}{2020}]{shu2020featuremetric}
\begin{bchapter}
\bauthor{\bsnm{Shu}, \binits{C.}},
\bauthor{\bsnm{Yu}, \binits{K.}},
\bauthor{\bsnm{Duan}, \binits{Z.}},
\bauthor{\bsnm{Yang}, \binits{K.}}:
\bctitle{Feature-metric loss for self-supervised learning of depth and
  egomotion}.
In: \bbtitle{European Conference on Computer Vision (ECCV)},
pp. \bfpage{572}--\blpage{588}
(\byear{2020}).
\doiurl{10.1007/978-3-030-58529-7_34}
\end{bchapter}
\endbibitem

%%% 33
\bibitem[\protect\citeauthoryear{Sim{\'e}oni et~al.}{2025}]{dinov3_2025}
\begin{barticle}
\bauthor{\bsnm{Sim{\'e}oni}, \binits{O.}},
\bauthor{\bsnm{Vo}, \binits{H.V.}},
\bauthor{\bsnm{Seitzer}, \binits{M.}},
\bauthor{\bsnm{Baldassarre}, \binits{F.}},
\bauthor{\bsnm{Oquab}, \binits{M.}},
\bauthor{\bsnm{Jose}, \binits{C.}},
\bauthor{\bsnm{Khalidov}, \binits{V.}},
\bauthor{\bsnm{Szafraniec}, \binits{M.}},
\bauthor{\bsnm{Yi}, \binits{S.}},
\bauthor{\bsnm{Ramamonjisoa}, \binits{M.}},
\bauthor{\bsnm{Massa}, \binits{F.}},
\bauthor{\bsnm{Haziza}, \binits{D.}},
\bauthor{\bsnm{Wehrstedt}, \binits{L.}},
\bauthor{\bsnm{Wang}, \binits{J.}},
\bauthor{\bsnm{Darcet}, \binits{T.}},
\bauthor{\bsnm{Moutakanni}, \binits{T.}},
\bauthor{\bsnm{Sentana}, \binits{L.}},
\bauthor{\bsnm{Roberts}, \binits{C.}},
\bauthor{\bsnm{Vedaldi}, \binits{A.}},
\bauthor{\bsnm{Tolan}, \binits{J.}},
\bauthor{\bsnm{Brandt}, \binits{J.}},
\bauthor{\bsnm{Couprie}, \binits{C.}},
\bauthor{\bsnm{Mairal}, \binits{J.}},
\bauthor{\bsnm{J{\'e}gou}, \binits{H.}},
\bauthor{\bsnm{Labatut}, \binits{P.}},
\bauthor{\bsnm{Bojanowski}, \binits{P.}}:
\batitle{{DINOv3}}.
\bjtitle{arXiv preprint arXiv:2508.10104}
(\byear{2025})
\doiurl{10.48550/arXiv.2508.10104}
\end{barticle}
\endbibitem

%%% 34
\bibitem[\protect\citeauthoryear{Simonyan and
  Zisserman}{2015}]{simonyan2015vgg}
\begin{bchapter}
\bauthor{\bsnm{Simonyan}, \binits{K.}},
\bauthor{\bsnm{Zisserman}, \binits{A.}}:
\bctitle{Very deep convolutional networks for large-scale image recognition}.
In: \bbtitle{International Conference on Learning Representations (ICLR)}
(\byear{2015})
\end{bchapter}
\endbibitem

%%% 35
\bibitem[\protect\citeauthoryear{Song et~al.}{2023}]{song2023sass}
\begin{bchapter}
\bauthor{\bsnm{Song}, \binits{T.}},
\bauthor{\bsnm{Kim}, \binits{S.}},
\bauthor{\bsnm{Sohn}, \binits{K.}}:
\bctitle{Unsupervised deep asymmetric stereo matching with spatially-adaptive
  self-similarity}.
In: \bbtitle{IEEE/CVF Conference on Computer Vision and Pattern Recognition
  (CVPR)}
(\byear{2023}).
\doiurl{10.1109/CVPR52729.2023.01314}
\end{bchapter}
\endbibitem

%%% 36
\bibitem[\protect\citeauthoryear{Spencer et~al.}{2020}]{spencer2020defeatnet}
\begin{bchapter}
\bauthor{\bsnm{Spencer}, \binits{J.}},
\bauthor{\bsnm{Bowden}, \binits{R.}},
\bauthor{\bsnm{Hadfield}, \binits{S.}}:
\bctitle{{DeFeat-Net}: General monocular depth via simultaneous unsupervised
  representation learning}.
In: \bbtitle{IEEE/CVF Conference on Computer Vision and Pattern Recognition
  (CVPR)}
(\byear{2020}).
\doiurl{10.1109/cvpr42600.2020.01441}
\end{bchapter}
\endbibitem

%%% 37
\bibitem[\protect\citeauthoryear{Stone et~al.}{2021}]{stone2021smurf}
\begin{bchapter}
\bauthor{\bsnm{Stone}, \binits{A.}},
\bauthor{\bsnm{Maurer}, \binits{D.}},
\bauthor{\bsnm{Ayvaci}, \binits{A.}},
\bauthor{\bsnm{Angelova}, \binits{A.}},
\bauthor{\bsnm{Jonschkowski}, \binits{R.}}:
\bctitle{{SMURF}: Self-teaching multi-frame unsupervised {RAFT} with full-image
  warping}.
In: \bbtitle{IEEE/CVF Conference on Computer Vision and Pattern Recognition
  (CVPR)}
(\byear{2021}).
\doiurl{10.1109/cvpr46437.2021.00388}
\end{bchapter}
\endbibitem

%%% 38
\bibitem[\protect\citeauthoryear{Tang et~al.}{2023}]{tang2023dift}
\begin{bchapter}
\bauthor{\bsnm{Tang}, \binits{L.}},
\bauthor{\bsnm{Jia}, \binits{M.}},
\bauthor{\bsnm{Wang}, \binits{Q.}},
\bauthor{\bsnm{Phoo}, \binits{C.P.}},
\bauthor{\bsnm{Hariharan}, \binits{B.}}:
\bctitle{Emergent correspondence from image diffusion}.
In: \bbtitle{Advances in Neural Information Processing Systems (NeurIPS)}
(\byear{2023}).
\doiurl{10.52202/075280-0068}
\end{bchapter}
\endbibitem

%%% 39
\bibitem[\protect\citeauthoryear{Teed and Deng}{2020}]{teed2020raft}
\begin{bchapter}
\bauthor{\bsnm{Teed}, \binits{Z.}},
\bauthor{\bsnm{Deng}, \binits{J.}}:
\bctitle{{RAFT}: Recurrent all-pairs field transforms for optical flow}.
In: \bbtitle{European Conference on Computer Vision (ECCV)}
(\byear{2020}).
\doiurl{10.1007/978-3-030-58536-5_24}
\end{bchapter}
\endbibitem

%%% 40
\bibitem[\protect\citeauthoryear{Tonioni et~al.}{2019a}]{tonioni2019realtime}
\begin{bchapter}
\bauthor{\bsnm{Tonioni}, \binits{A.}},
\bauthor{\bsnm{Tosi}, \binits{F.}},
\bauthor{\bsnm{Poggi}, \binits{M.}},
\bauthor{\bsnm{Mattoccia}, \binits{S.}},
\bauthor{\bsnm{Di~Stefano}, \binits{L.}}:
\bctitle{Real-time self-adaptive deep stereo}.
In: \bbtitle{IEEE/CVF Conference on Computer Vision and Pattern Recognition
  (CVPR)},
pp. \bfpage{195}--\blpage{204}
(\byear{2019}a).
\doiurl{10.1109/cvpr.2019.00028}
\end{bchapter}
\endbibitem

%%% 41
\bibitem[\protect\citeauthoryear{Tonioni et~al.}{2019b}]{tonioni2019learning}
\begin{bchapter}
\bauthor{\bsnm{Tonioni}, \binits{A.}},
\bauthor{\bsnm{Rahnama}, \binits{O.}},
\bauthor{\bsnm{Joy}, \binits{T.}},
\bauthor{\bsnm{Di~Stefano}, \binits{L.}},
\bauthor{\bsnm{Ajanthan}, \binits{T.}},
\bauthor{\bsnm{Torr}, \binits{P.H.S.}}:
\bctitle{Learning to adapt for stereo}.
In: \bbtitle{IEEE/CVF Conference on Computer Vision and Pattern Recognition
  (CVPR)},
pp. \bfpage{9661}--\blpage{9670}
(\byear{2019}b).
\doiurl{10.1109/cvpr.2019.00989}
\end{bchapter}
\endbibitem

%%% 42
\bibitem[\protect\citeauthoryear{Tumanyan
  et~al.}{2024}]{tumanyan2024dinotracker}
\begin{bchapter}
\bauthor{\bsnm{Tumanyan}, \binits{N.}},
\bauthor{\bsnm{Singer}, \binits{A.}},
\bauthor{\bsnm{Bagon}, \binits{S.}},
\bauthor{\bsnm{Dekel}, \binits{T.}}:
\bctitle{{DINO-Tracker}: Taming {DINO} for self-supervised point tracking in a
  single video}.
In: \bbtitle{European Conference on Computer Vision (ECCV)}
(\byear{2024}).
\doiurl{10.1007/978-3-031-73347-5_21}
\end{bchapter}
\endbibitem

%%% 43
\bibitem[\protect\citeauthoryear{Vankadari et~al.}{2024}]{vankadari2024dusk}
\begin{bchapter}
\bauthor{\bsnm{Vankadari}, \binits{M.}},
\bauthor{\bsnm{Hodgson}, \binits{S.}},
\bauthor{\bsnm{Shin}, \binits{S.}},
\bauthor{\bsnm{Zhou}, \binits{K.}},
\bauthor{\bsnm{Markham}, \binits{A.}},
\bauthor{\bsnm{Trigoni}, \binits{N.}}:
\bctitle{Dusk till dawn: Self-supervised nighttime stereo depth estimation
  using visual foundation models}.
In: \bbtitle{IEEE International Conference on Robotics and Automation (ICRA)}
(\byear{2024}).
\doiurl{10.1109/icra57147.2024.10610318}
\end{bchapter}
\endbibitem

%%% 44
\bibitem[\protect\citeauthoryear{Wang et~al.}{2020}]{wang2020fasterstereo}
\begin{bchapter}
\bauthor{\bsnm{Wang}, \binits{H.}},
\bauthor{\bsnm{Wang}, \binits{X.}},
\bauthor{\bsnm{Song}, \binits{J.}},
\bauthor{\bsnm{Lei}, \binits{J.}},
\bauthor{\bsnm{Song}, \binits{M.}}:
\bctitle{Faster self-adaptive deep stereo}.
In: \bbtitle{Asian Conference on Computer Vision (ACCV)}
(\byear{2020}).
\doiurl{10.1007/978-3-030-69525-5_11}
\end{bchapter}
\endbibitem

%%% 45
\bibitem[\protect\citeauthoryear{Wang et~al.}{2024a}]{wang2024dust3r}
\begin{bchapter}
\bauthor{\bsnm{Wang}, \binits{S.}},
\bauthor{\bsnm{Leroy}, \binits{V.}},
\bauthor{\bsnm{Cabon}, \binits{Y.}},
\bauthor{\bsnm{Chidlovskii}, \binits{B.}},
\bauthor{\bsnm{Revaud}, \binits{J.}}:
\bctitle{{DUSt3R}: Geometric {3D} vision made easy}.
In: \bbtitle{IEEE/CVF Conference on Computer Vision and Pattern Recognition
  (CVPR)},
pp. \bfpage{20697}--\blpage{20709}
(\byear{2024}a).
\doiurl{10.1109/CVPR52733.2024.01956}
\end{bchapter}
\endbibitem

%%% 46
\bibitem[\protect\citeauthoryear{Wang et~al.}{2026a}]{wang2025rose}
\begin{barticle}
\bauthor{\bsnm{Wang}, \binits{Y.}},
\bauthor{\bsnm{Hu}, \binits{J.}},
\bauthor{\bsnm{Hou}, \binits{J.}},
\bauthor{\bsnm{Zhang}, \binits{C.}},
\bauthor{\bsnm{Yang}, \binits{R.}},
\bauthor{\bsnm{Wu}, \binits{D.O.}}:
\batitle{{RoSe}: Robust self-supervised stereo matching under adverse weather
  conditions}.
\bjtitle{IEEE Transactions on Circuits and Systems for Video Technology}
\bvolume{36}(\bissue{4}),
\bfpage{4123}--\blpage{4137}
(\byear{2026}a)
\doiurl{10.1109/TCSVT.2025.3622186}
\end{barticle}
\endbibitem

%%% 47
\bibitem[\protect\citeauthoryear{Wang et~al.}{2026b}]{wang2026smformer}
\begin{barticle}
\bauthor{\bsnm{Wang}, \binits{Y.}},
\bauthor{\bsnm{Yang}, \binits{Z.}},
\bauthor{\bsnm{Zheng}, \binits{J.}},
\bauthor{\bsnm{Zhang}, \binits{Z.}},
\bauthor{\bsnm{Wu}, \binits{D.O.}},
\bauthor{\bsnm{Guo}, \binits{Y.}}:
\batitle{{SMFormer}: Empowering self-supervised stereo matching via foundation
  models and data augmentation}.
\bjtitle{IEEE Transactions on Image Processing}
\bvolume{35},
\bfpage{4494}--\blpage{4508}
(\byear{2026}b)
\doiurl{10.1109/TIP.2026.3684415}
\end{barticle}
\endbibitem

%%% 48
\bibitem[\protect\citeauthoryear{Weinzaepfel
  et~al.}{2023}]{weinzaepfel2023croco}
\begin{bchapter}
\bauthor{\bsnm{Weinzaepfel}, \binits{P.}},
\bauthor{\bsnm{Lucas}, \binits{T.}},
\bauthor{\bsnm{Leroy}, \binits{V.}},
\bauthor{\bsnm{Cabon}, \binits{Y.}},
\bauthor{\bsnm{Arora}, \binits{V.}},
\bauthor{\bsnm{Br{\'e}gier}, \binits{R.}},
\bauthor{\bsnm{Csurka}, \binits{G.}},
\bauthor{\bsnm{Antsfeld}, \binits{L.}},
\bauthor{\bsnm{Chidlovskii}, \binits{B.}},
\bauthor{\bsnm{Revaud}, \binits{J.}}:
\bctitle{{CroCo} v2: Improved cross-view completion pre-training for stereo
  matching and optical flow}.
In: \bbtitle{IEEE/CVF International Conference on Computer Vision (ICCV)},
pp. \bfpage{17969}--\blpage{17980}
(\byear{2023}).
\doiurl{10.1109/ICCV51070.2023.01647}
\end{bchapter}
\endbibitem

%%% 49
\bibitem[\protect\citeauthoryear{Wen
  et~al.}{2026}]{wen2026fastfoundationstereo}
\begin{bchapter}
\bauthor{\bsnm{Wen}, \binits{B.}},
\bauthor{\bsnm{Dewan}, \binits{S.}},
\bauthor{\bsnm{Birchfield}, \binits{S.}}:
\bctitle{{Fast-FoundationStereo}: Real-time zero-shot stereo matching}.
In: \bbtitle{IEEE/CVF Conference on Computer Vision and Pattern Recognition
  (CVPR)},
pp. \bfpage{7513}--\blpage{7524}
(\byear{2026})
\end{bchapter}
\endbibitem

%%% 50
\bibitem[\protect\citeauthoryear{Wen et~al.}{2025}]{wen2025foundationstereo}
\begin{bchapter}
\bauthor{\bsnm{Wen}, \binits{B.}},
\bauthor{\bsnm{Trepte}, \binits{M.}},
\bauthor{\bsnm{Aribido}, \binits{J.}},
\bauthor{\bsnm{Kautz}, \binits{J.}},
\bauthor{\bsnm{Gallo}, \binits{O.}},
\bauthor{\bsnm{Birchfield}, \binits{S.}}:
\bctitle{{FoundationStereo}: Zero-shot stereo matching}.
In: \bbtitle{IEEE/CVF Conference on Computer Vision and Pattern Recognition
  (CVPR)},
pp. \bfpage{5249}--\blpage{5260}
(\byear{2025}).
\doiurl{10.1109/CVPR52734.2025.00495}
\end{bchapter}
\endbibitem

%%% 51
\bibitem[\protect\citeauthoryear{Xie et~al.}{2026}]{xie2026coprou}
\begin{botherref}
\oauthor{\bsnm{Xie}, \binits{J.}},
\oauthor{\bsnm{Dhaouadi}, \binits{O.}},
\oauthor{\bsnm{Chen}, \binits{W.}},
\oauthor{\bsnm{Meier}, \binits{J.}},
\oauthor{\bsnm{Bauer}, \binits{Z.}},
\oauthor{\bsnm{Pollefeys}, \binits{M.}},
\oauthor{\bsnm{Cremers}, \binits{D.}}:
Combining projected uncertainty for self-supervised visual odometry: From
  two-frame to multi-frame.
\textit{International Journal of Computer Vision}
\textbf{134}(7)
(2026)
\doiurl{10.1007/s11263-026-02915-y} .
Article 330
\end{botherref}
\endbibitem

%%% 52
\bibitem[\protect\citeauthoryear{Xu et~al.}{2023}]{xu2023igev}
\begin{bchapter}
\bauthor{\bsnm{Xu}, \binits{G.}},
\bauthor{\bsnm{Wang}, \binits{X.}},
\bauthor{\bsnm{Ding}, \binits{X.}},
\bauthor{\bsnm{Yang}, \binits{X.}}:
\bctitle{Iterative geometry encoding volume for stereo matching}.
In: \bbtitle{IEEE/CVF Conference on Computer Vision and Pattern Recognition
  (CVPR)}
(\byear{2023}).
\doiurl{10.1109/cvpr52729.2023.02099}
\end{bchapter}
\endbibitem

%%% 53
\bibitem[\protect\citeauthoryear{Yang et~al.}{2019}]{yang2019drivingstereo}
\begin{bchapter}
\bauthor{\bsnm{Yang}, \binits{G.}},
\bauthor{\bsnm{Song}, \binits{X.}},
\bauthor{\bsnm{Huang}, \binits{C.}},
\bauthor{\bsnm{Deng}, \binits{Z.}},
\bauthor{\bsnm{Shi}, \binits{J.}},
\bauthor{\bsnm{Zhou}, \binits{B.}}:
\bctitle{{DrivingStereo}: A large-scale dataset for stereo matching in
  autonomous driving scenarios}.
In: \bbtitle{IEEE/CVF Conference on Computer Vision and Pattern Recognition
  (CVPR)}
(\byear{2019}).
\doiurl{10.1109/cvpr.2019.00099}
\end{bchapter}
\endbibitem

%%% 54
\bibitem[\protect\citeauthoryear{Yang et~al.}{2024}]{yang2024depthanything}
\begin{bchapter}
\bauthor{\bsnm{Yang}, \binits{L.}},
\bauthor{\bsnm{Kang}, \binits{B.}},
\bauthor{\bsnm{Huang}, \binits{Z.}},
\bauthor{\bsnm{Xu}, \binits{X.}},
\bauthor{\bsnm{Feng}, \binits{J.}},
\bauthor{\bsnm{Zhao}, \binits{H.}}:
\bctitle{Depth anything: Unleashing the power of large-scale unlabeled data}.
In: \bbtitle{IEEE/CVF Conference on Computer Vision and Pattern Recognition
  (CVPR)},
pp. \bfpage{10371}--\blpage{10381}
(\byear{2024}).
\doiurl{10.1109/CVPR52733.2024.00987}
\end{bchapter}
\endbibitem

%%% 55
\bibitem[\protect\citeauthoryear{Zhai et~al.}{2023}]{zhai2023siglip}
\begin{bchapter}
\bauthor{\bsnm{Zhai}, \binits{X.}},
\bauthor{\bsnm{Mustafa}, \binits{B.}},
\bauthor{\bsnm{Kolesnikov}, \binits{A.}},
\bauthor{\bsnm{Beyer}, \binits{L.}}:
\bctitle{Sigmoid loss for language image pre-training}.
In: \bbtitle{IEEE/CVF International Conference on Computer Vision (ICCV)},
pp. \bfpage{11941}--\blpage{11952}
(\byear{2023}).
\doiurl{10.1109/ICCV51070.2023.01100}
\end{bchapter}
\endbibitem

%%% 56
\bibitem[\protect\citeauthoryear{Zhan et~al.}{2018}]{zhan2018deepfeature}
\begin{bchapter}
\bauthor{\bsnm{Zhan}, \binits{H.}},
\bauthor{\bsnm{Garg}, \binits{R.}},
\bauthor{\bsnm{Weerasekera}, \binits{C.S.}},
\bauthor{\bsnm{Li}, \binits{K.}},
\bauthor{\bsnm{Agarwal}, \binits{H.}},
\bauthor{\bsnm{Reid}, \binits{I.}}:
\bctitle{Unsupervised learning of monocular depth estimation and visual
  odometry with deep feature reconstruction}.
In: \bbtitle{IEEE/CVF Conference on Computer Vision and Pattern Recognition
  (CVPR)},
pp. \bfpage{340}--\blpage{349}
(\byear{2018}).
\doiurl{10.1109/CVPR.2018.00043}
\end{bchapter}
\endbibitem

%%% 57
\bibitem[\protect\citeauthoryear{Zhang
  et~al.}{2024}]{zhang2024pretrainedstereo}
\begin{barticle}
\bauthor{\bsnm{Zhang}, \binits{J.}},
\bauthor{\bsnm{Huang}, \binits{L.}},
\bauthor{\bsnm{Bai}, \binits{X.}},
\bauthor{\bsnm{Zheng}, \binits{J.}},
\bauthor{\bsnm{Gu}, \binits{L.}},
\bauthor{\bsnm{Hancock}, \binits{E.R.}}:
\batitle{Exploring the usage of pre-trained features for stereo matching}.
\bjtitle{International Journal of Computer Vision (IJCV)}
\bvolume{132}(\bissue{10}),
\bfpage{4305}--\blpage{4326}
(\byear{2024})
\doiurl{10.1007/s11263-024-02090-y}
\end{barticle}
\endbibitem

%%% 58
\bibitem[\protect\citeauthoryear{Zhang et~al.}{2023a}]{zhang2023sddino}
\begin{bchapter}
\bauthor{\bsnm{Zhang}, \binits{J.}},
\bauthor{\bsnm{Herrmann}, \binits{C.}},
\bauthor{\bsnm{Hur}, \binits{J.}},
\bauthor{\bsnm{Polania~Cabrera}, \binits{L.}},
\bauthor{\bsnm{Jampani}, \binits{V.}},
\bauthor{\bsnm{Sun}, \binits{D.}},
\bauthor{\bsnm{Yang}, \binits{M.-H.}}:
\bctitle{A tale of two features: Stable diffusion complements {DINO} for
  zero-shot semantic correspondence}.
In: \bbtitle{Advances in Neural Information Processing Systems (NeurIPS)}
(\byear{2023}a).
\doiurl{10.52202/075280-1973}
\end{bchapter}
\endbibitem

%%% 59
\bibitem[\protect\citeauthoryear{Zhang et~al.}{2023b}]{zhang2023litemono}
\begin{bchapter}
\bauthor{\bsnm{Zhang}, \binits{N.}},
\bauthor{\bsnm{Nex}, \binits{F.}},
\bauthor{\bsnm{Vosselman}, \binits{G.}},
\bauthor{\bsnm{Kerle}, \binits{N.}}:
\bctitle{{Lite-Mono}: A lightweight {CNN} and transformer architecture for
  self-supervised monocular depth estimation}.
In: \bbtitle{IEEE/CVF Conference on Computer Vision and Pattern Recognition
  (CVPR)}
(\byear{2023}b).
\doiurl{10.1109/cvpr52729.2023.01778}
\end{bchapter}
\endbibitem

%%% 60
\bibitem[\protect\citeauthoryear{Zhang et~al.}{2018}]{zhang2018lpips}
\begin{bchapter}
\bauthor{\bsnm{Zhang}, \binits{R.}},
\bauthor{\bsnm{Isola}, \binits{P.}},
\bauthor{\bsnm{Efros}, \binits{A.A.}},
\bauthor{\bsnm{Shechtman}, \binits{E.}},
\bauthor{\bsnm{Wang}, \binits{O.}}:
\bctitle{The unreasonable effectiveness of deep features as a perceptual
  metric}.
In: \bbtitle{IEEE/CVF Conference on Computer Vision and Pattern Recognition
  (CVPR)}
(\byear{2018}).
\doiurl{10.1109/cvpr.2018.00068}
\end{bchapter}
\endbibitem

%%% 61
\bibitem[\protect\citeauthoryear{Zhang et~al.}{2025}]{hybriddepth2025}
\begin{bchapter}
\bauthor{\bsnm{Zhang}, \binits{W.}},
\bauthor{\bsnm{Liu}, \binits{H.}},
\bauthor{\bsnm{Li}, \binits{B.}},
\bauthor{\bsnm{He}, \binits{J.}},
\bauthor{\bsnm{Qi}, \binits{Z.}},
\bauthor{\bsnm{Wang}, \binits{Y.}},
\bauthor{\bsnm{Zhao}, \binits{S.}},
\bauthor{\bsnm{Yu}, \binits{X.}},
\bauthor{\bsnm{Zeng}, \binits{W.}},
\bauthor{\bsnm{Jin}, \binits{X.}}:
\bctitle{Hybrid-grained feature aggregation with coarse-to-fine language
  guidance for self-supervised monocular depth estimation}.
In: \bbtitle{IEEE/CVF International Conference on Computer Vision (ICCV)},
pp. \bfpage{6678}--\blpage{6692}
(\byear{2025}).
\doiurl{10.1109/iccv51701.2025.00629}
\end{bchapter}
\endbibitem

%%% 62
\bibitem[\protect\citeauthoryear{Zhou et~al.}{2017}]{zhou2017sfmlearner}
\begin{bchapter}
\bauthor{\bsnm{Zhou}, \binits{T.}},
\bauthor{\bsnm{Brown}, \binits{M.}},
\bauthor{\bsnm{Snavely}, \binits{N.}},
\bauthor{\bsnm{Lowe}, \binits{D.G.}}:
\bctitle{Unsupervised learning of depth and ego-motion from video}.
In: \bbtitle{IEEE Conference on Computer Vision and Pattern Recognition (CVPR)}
(\byear{2017}).
\doiurl{10.1109/cvpr.2017.700}
\end{bchapter}
\endbibitem

\end{thebibliography}

\end{document}